\pdfoutput=1
\PassOptionsToPackage{sort&compress}{natbib}
\PassOptionsToPackage{expansion=false}{microtype}
\documentclass[10pt,a4paper,numbers]{nus-techreport}
\usepackage{tikz,needspace,placeins}
\usepackage[scaled=.95]{helvet}

\usepackage{array,pifont}

\definecolor{Ink}{HTML}{162F39}
\definecolor{Blue}{HTML}{006E69}
\definecolor{Sky}{HTML}{E4F2EF}
\definecolor{Rose}{HTML}{B14835}
\definecolor{TblHead}{HTML}{E6EDF2}
\definecolor{TblRule}{HTML}{667986}
\definecolor{GoalBand}{HTML}{DCEBF7}
\definecolor{LocalBand}{HTML}{E7E8EC}
\definecolor{TextBand}{HTML}{EAE4F6}
\definecolor{DirectBand}{HTML}{F8E6D4}
\definecolor{PlanBand}{HTML}{DAECEA}
\definecolor{CodeBand}{HTML}{C1E5DA}
\colorlet{TblOurs}{CodeBand!63!white}
\newcommand{\tbl}{\centering\rmfamily\mdseries\vitaltablefont\color{black}%
  \arrayrulecolor{TblRule}\renewcommand{\arraystretch}{1.12}\setlength{\tabcolsep}{5pt}%
  \setlength{\aboverulesep}{0pt}\setlength{\belowrulesep}{0pt}}
\newcommand{\widetbl}[1]{\tbl\setlength{\tabcolsep}{#1}\renewcommand{\arraystretch}{1.15}}
\newcommand{\groupsep}{\specialrule{0.32pt}{0pt}{0pt}}
\newcommand{\tablehead}{\rowcolor{TblHead}}
\newcommand{\policygroup}[3]{%
  \multicolumn{#1}{l}{\cellcolor{#2}\fontsize{8.5}{10}\selectfont
    \bfseries\itshape\color{Ink}#3}\\}
\newcommand{\skword}[1]{{\color{Blue}\bfseries #1}}
\newcommand{\skop}[1]{{\color{Rose}#1}}
\newcommand{\skillentry}[4]{%
  #1 & \parbox[c]{145pt}{\centering #2\\[1.3pt]\textit{\color{Ink!77!white}#3}} &
  \tikz[baseline=(snippet.base)]{
    \node[fill=TblHead!38!white,draw=TblHead!86!TblRule,line width=.35pt,
      rounded corners=2pt,inner xsep=5pt,inner ysep=2pt] (snippet)
      {\parbox[c]{254pt}{\raggedright\fontfamily{txtt}\fontsize{8.5}{9.25}\selectfont\color{Ink}\strut #4\strut}};
  }\\\noalign{\vskip 2.55pt}}
\newcommand{\up}{\kern.07em\scalebox{.86}{$\uparrow$}}
\newcommand{\dn}{\kern.07em\scalebox{.86}{$\downarrow$}}
\newcommand{\ours}[1]{{\color{reportAccent}\bfseries #1}}
\newcommand{\concept}[1]{\textcolor{Blue}{\textit{#1}}}
\newcommand{\independent}[1]{\par\noindent\textcolor{Blue}{#1}\enspace\ignorespaces}
\newcommand{\vitaltablefont}{\small}
\newcommand{\plot}[1]{\centering\includegraphics[width=\linewidth]{#1.pdf}}
\makeatletter

\newcommand{\vitalfigurecaption}{\def\@captype{figure}\caption}
\newcommand{\vitaltablecaption}{\def\@captype{table}\caption}
\newcommand{\vitalappendixfloats}{%
  \raggedbottom
  \let\vitalmainmakecaption\@makecaption
  \long\def\@makecaption##1##2{\begingroup
    \fontsize{8.2}{9.2}\selectfont\vitalmainmakecaption{##1}{##2}\endgroup}%
  \setlength{\abovecaptionskip}{3pt}\setlength{\belowcaptionskip}{2pt}%
  \setcounter{table}{0}\setcounter{figure}{0}%
  \setcounter{topnumber}{5}\setcounter{bottomnumber}{3}\setcounter{totalnumber}{6}%
  \renewcommand{\topfraction}{0.95}\renewcommand{\bottomfraction}{0.85}%
  \renewcommand{\textfraction}{0.03}\renewcommand{\floatpagefraction}{0.80}%
  \setlength{\textfloatsep}{10pt plus 2pt minus 2pt}%
  \setlength{\floatsep}{8pt plus 2pt minus 2pt}%
  \setlength{\intextsep}{8pt plus 2pt minus 2pt}%
  \setlength{\@fptop}{0pt}%
  \setlength{\@fpsep}{8pt plus 2pt minus 2pt}%
  \setlength{\@fpbot}{0pt plus 1fil}%
  \renewcommand{\thetable}{A\arabic{table}}%
  \renewcommand{\thefigure}{A\arabic{figure}}%
  \renewcommand{\theHtable}{appendix.\arabic{table}}%
  \renewcommand{\theHfigure}{appendix.\arabic{figure}}%
}
\makeatother

\reportsetup{accent=006E69,secondary=B14835,title-size=22pt,title-leading=25pt,
  author-size=10.5pt,author-leading=13.2pt,abstract-title-size=16pt,
  abstract-title-leading=18pt,resource-layout=inline}
\title{Code of Conduct:\\{\fontsize{15pt}{18pt}\selectfont Code-Only Policies for Embodied Urban Navigation}}
\reportauthor[1]{Alan Liang}
\reportauthor[1]{Mengyang Li}
\reportauthor[1]{Shengmin Song}
\reportauthor[1]{Youquan Liu}
\reportauthor[1]{Minghao Wang}
\reportauthor[2]{Yu Yang}
\reportauthor[3]{Dongyue Lu}
\reportauthor[3]{Wei Chow}
\reportauthor[3]{Yue Liao}
\reportauthor[3]{Lingdong Kong}
\reportauthor[1,\correspondingmark]{Runnan Chen}
\reportaffiliation[1]{Shanghai Innovation Institute (ESI Lab)}
\reportaffiliation[2]{Zhejiang University}
\reportaffiliation[3]{National University of Singapore}
\reportrole[\correspondingmark]{Corresponding author}
\makeatletter
\renewcommand\nr@resourceformat[3]{%
  \href{#3}{\tikz[baseline=(pill.base)]{%
    \node[fill=reportLightTint,draw=reportAccent!38!white,line width=0.45pt,
      rounded corners=3pt,inner xsep=5.5pt,inner ysep=2pt,
      font=\fontsize{8.3}{9.5}\selectfont\sffamily,text=reportInk] (pill)
      {\textcolor{reportAccent}{#1}\hspace{0.42em}#2};}}}
\renewcommand\nr@resourceseparator{\hspace{0.65em}\allowbreak}
\tcbset{nrAbstract/.append style={top=3.8mm,bottom=3.8mm,before skip=4pt,after skip=4pt}}
\makeatother
\reportresource[project]{\textbf{\color{reportDeepAccent}Project Page}\hspace{0.45em}{\color{reportAccent!45!white}\vrule width 0.5pt}\hspace{0.45em}https://sii-esilab.github.io/coco}{https://sii-esilab.github.io/coco}
\reportresource[code]{\textbf{\color{reportDeepAccent}GitHub}\hspace{0.45em}{\color{reportAccent!45!white}\vrule width 0.5pt}\hspace{0.45em}https://github.com/SII-ESILab/CoCo}{https://github.com/SII-ESILab/CoCo}
\AtBeginDocument{\hypersetup{
  pdftitle={Code of Conduct: Code-Only Policies for Embodied Urban Navigation},
  citecolor=reportAccent,linkcolor=reportAccent,urlcolor=reportAccent,bookmarksnumbered=true}}
\DeclareMathSizes{11}{11}{8}{5}

\setcitestyle{numbers,square,comma}
\renewcommand{\topfraction}{.94}
\renewcommand{\bottomfraction}{.85}
\renewcommand{\textfraction}{.04}
\renewcommand{\floatpagefraction}{.80}
\DeclareMathSizes{8.8}{8.8}{6}{5}
\DeclareMathSizes{8.5}{8}{6}{5}
\DeclareMathSizes{9}{9}{6}{5}
\renewcommand{\vitaltablefont}{\fontsize{9}{10.35}\selectfont}

\DeclareCaptionFont{vitalCaption}{\fontsize{10pt}{12pt}\selectfont}
\DeclareCaptionFormat{monoTable}{{\sffamily\bfseries\color{reportAccent}#1 #2} \color{black}#3}
\makeatletter
\AtEndCaption{\ifdefstring{\@captype}{table}{\vspace{-0.1cm}}{}}
\makeatother

\pretocmd{\section}{\Needspace{6\baselineskip}}{}%
  {\PackageError{vital}{Cannot reserve space before sections}{Check the report class.}}

\newsavebox{\vitalpagebox}
\makeatletter
\renewcommand\ps@nusreport{%
  \def\@oddfoot{%
    \begingroup
    \sffamily\bfseries
    \fontsize{\nr@pagesize}{\nr@pageleading}\selectfont
    \color{reportAccent}%
    \sbox{\vitalpagebox}{\thepage}%
    \ifnum\value{page}>1\relax
      \raisebox{\dimexpr(\ht\vitalpagebox-\dp\vitalpagebox-2.5pt)/2\relax}{%
        \rule{12mm}{2.5pt}}%
    \fi
    \hfil\usebox{\vitalpagebox}%
    \endgroup}%
  \let\@evenfoot\@oddfoot
  \let\@oddhead\@empty
  \let\@evenhead\@empty}
\patchcmd{\reportabstract}{\nr@abstract\par}{%
  \fontsize{11pt}{13.5pt}\selectfont\nr@abstract\par
}{}{\PackageError{vital}{Cannot set abstract body size}{Check the report abstract layout.}}
\makeatother

\graphicspath{{figures/}}
\abstract{\leavevmode Just as in human social life, most smooth motions along an urban sidewalk are continuous and permissible, while safe conduct hinges on excluding discrete inadmissible actions.
Learning those boundaries from demonstrations demands broad coverage of rare encounters, whereas online language agents handle unfamiliar scenes only by consuming inference time while traffic keeps moving.
We present \textbf{Code of Conduct} (CoCo), a Code-Only-as-Policy framework in which an offline coding agent revises executable functions via recursive self-improvement to cover both common norms and corner cases.
On the street, these discrete skills predict gap occupancy, verify ground support and constrain a continuous planner without online language calls.
To test interactive conduct, we introduce \textbf{CityNav}, a shared-clock benchmark covering crowded sidewalks, intersections and shared streets across varied traffic and weather.
On CityNav, CoCo achieves \textbf{33.60\%} safe success and outperforms the strongest online vision language agent by \textbf{2.10$\times$} while using only 27\% of its per-step compute.
Under sparse goals, CoCo outperforms FlowPilot by \textbf{3.73$\times$}, and the identical library transfers zero-shot to real reconstructions in ABotN-Bench, where it reaches \textbf{89.8\%} outdoor PointBench success to surpass ABot-N0 and approach ABot-N1.
These results establish Code-Only-as-Policy as a more general, interpretable and safer paradigm for embodied urban navigation.
}

\begin{document}
\newgeometry{top=1.2cm,bottom=1.3cm,left=2.5cm,right=2.5cm}
\maketitle
\vspace{-4pt}
\begin{figure}[!h]
  \centering
  \includegraphics[width=0.95\linewidth]{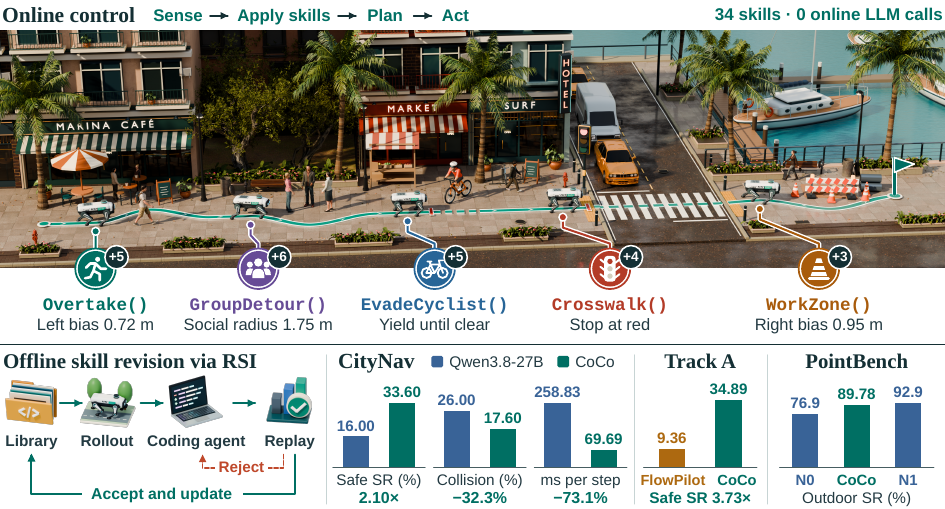}
  \caption{\textbf{Code-Only-as-Policy pairs discrete skills with LLM-driven self-improvement for urban navigation.} Because most sidewalk motions are continuous and permissible, CoCo focuses discrete skills on excluding inadmissible actions while a coding agent covers common and corner cases via paired replays. Here skills combine without online LLM calls to pass a group, yield to a cyclist and stop at red ($+n$ counts active skills), outperforming Qwen3.8-27B with Plan by $2.10\times$ at 27\% compute and reaching 89.8\% on outdoor PointBench.}
  \label{fig:teaser}
\end{figure}
\vspace{-2pt}
\reportabstract
\restoregeometry
\section{Introduction}\label{sec:intro}

Just as in human social life, most physically smooth motions along an urban sidewalk are continuous and permissible, while safe social conduct depends on excluding a discrete set of inadmissible actions.
The exact curve of one pedestrian walk rarely transfers to the next intersection, whereas discrete norms such as yielding to an oncoming cyclist or halting at red apply across an entire city.
As illustrated in Fig.~\ref{fig:teaser}, even a routine detour around a stationary group can carry a robot directly into a crossing where it must immediately yield to a passing bicycle.
Recent learned navigation policies draw on walking videos, expert demonstrations and human preference judgments to extract rich motion regularities and preserve multimodal paths~\citep{CityWalker,SCAND,FlowPilot,DiffusionPolicy,NoMaD}.

Yet continuous street motion faces sharply discontinuous social consequences.
End-to-end visuomotor models act as monolithic neural brains that entangle smooth steering with rare regulatory boundaries inside opaque weights.
A single step off a level curb into traffic exposes an error that cannot be directly inspected or repaired.
Online vision language agents instead reason through each unfamiliar encounter from scratch, consuming critical reaction time on repeated model calls while nearby pedestrians and vehicles keep moving.

Realizing embodied social navigation through executable code can look like a departure from learning-based brains or even a historical regression toward classical rule-based control.
Classical hand-crafted rules failed not because discrete logic mismatches social norms, however, but because human engineers could never anticipate or maintain the long tail of street exceptions.
Large language models overturn that limitation.
In the foundation-model era, coding agents can synthesize and revise executable functions to cover both common conventions and rare corner cases.
Because discrete admissibility conditions transfer across streets far better than raw trajectories while tracking persistent history such as an earlier stop, executable code matches urban conduct.

Building on Code-Only-as-Policy (CoaP)~\citep{COAP}, we present \textbf{Code of Conduct} (CoCo), a framework pairing discrete, inspectable skills revised via recursive self-improvement (RSI) with a continuous local motion planner.
Offline, a coding agent inspects structured failure traces and writes targeted code edits to fill newly exposed corner cases.
Paired replays on fixed journeys then accept only verified revisions into the library.
Online, these skills execute deterministically at control rate without calling a language model, checking gap timing, ground support and traffic signals to exclude inadmissible maneuvers while leaving smooth trajectories to the planner.

This design departs from prior embodied navigation paradigms along three checkable axes.
Unlike online vision language agents that query a model at coarse intervals and hold open-loop decisions as traffic moves, CoCo amortizes reasoning offline so every constraint updates at control rate.
In contrast to learned goal policies and foundation models such as FlowPilot~\citep{FlowPilot} and ABot-N1~\citep{ABotN1}, which couple geometry and social conduct inside monolithic weights, CoCo separates symbolic conduct functions from local geometric planning so decision boundaries stay auditable.
Whereas earlier code-as-policy frameworks target discrete task sequencing or manipulation~\citep{CodeAsPolicies,COAP}, CoCo operates on continuous multi-agent streets and formalizes each edit's reach.

Offline code revision raises a central question of behavioral scope.
Because modifying one function alters which future streets a robot reaches, we derive a formal decomposition in Section~\ref{sec:reach} linking an edit's first trigger opportunity, its first command divergence and the resulting journey outcome.
This account separates two regimes that activation counts conflate, since a rare crossing rule can influence every trip while a frequent rule can be masked by stricter constraints.
Testing counterfactual timing requires other road users to react to shifted arrivals, which static walk recordings cannot capture.
We therefore introduce \textbf{CityNav}, an interactive shared-clock benchmark spanning 2,800 tasks across 134 districts, varied weather and three distinct route-guidance levels.

Across the 500 held-out CityNav test journeys, CoCo reaches 33.60\% safe success and outperforms the strongest online vision language agent by 2.10$\times$ at only 27\% of its per-step computation time.
Under matched sparse corners, CoCo outperforms FlowPilot~\citep{FlowPilot}, the strongest learned policy evaluated, by 3.73$\times$ in safe success rate.
The exact same library transfers zero-shot to 3D Gaussian splatting reconstructions of real streets and buildings in ABotN-Bench~\citep{ABotN1} without task-specific navigation pretraining.
On outdoor PointBench, CoCo achieves 89.8\% success, outperforming ABot-N0~\citep{ABotN0} by 12.9 percentage points and approaching ABot-N1~\citep{ABotN1} at 92.9\%.
It also achieves 88.8\% indoor success and reaches 96.3\% on POIBench given entrance coordinates.

Paired replays of a single offline edit on CityNav confirm our reach decomposition by showing how narrowing one occluded-corner rule changes commands on nearly every journey even when net success shifts slightly.
Far from a step backward, combining discrete code policies with LLM-driven RSI positions CoaP as a more general, interpretable and safer paradigm for embodied urban navigation across simulated and reconstructed real-world streets.
By uniting executable skills in Section~\ref{sec:method}, interactive evaluation in Section~\ref{sec:citynav} and transfer and revision analysis in Section~\ref{sec:experiments}, CoCo offers an auditable path for robots to accumulate conduct rules from experience.

\section{Related Work}\label{sec:related}

\subsection{Executable policies and skill revision}

What a robot stores as executable code determines which parts of its behavior generalize across new encounters.
Code as Policies~\citep{CodeAsPolicies} and ProgPrompt~\citep{ProgPrompt} compose language-generated calls to parameterized robot skills, a paradigm subsequently extended to service and manipulation domains~\citep{CodeBotler,RoboScript}.
Rather than emitting low-level actions directly, VoxPoser~\citep{VoxPoser} and ReKep~\citep{ReKep} translate spatial and relational objectives into cost landscapes handled by a continuous solver, while reward machines~\citep{RewardMachines} encode non-Markovian task logic whose transitions depend on past events.
To incorporate deployment experience into code, recent systems expand libraries of reusable procedures~\citep{Voyager}, synthesize training tasks and rewards~\citep{GenSim,Eureka} or iteratively repair control programs from execution traces~\citep{ModuLoop,AOR,ACE}, motivating standardized robot code interfaces for evaluation~\citep{CodeActionBench}.
STOP~\citep{STOP} and the Darwin G{\"o}del Machine~\citep{DGM} carry this idea further by revising the self-improvement mechanism itself.
Our work builds directly on Code-Only-as-Policy~\citep{COAP}, which maintains both persistent state and decision procedures in inspectable source code.
In contrast to prior manipulation and discrete task frameworks, CoCo applies offline code revision to a priority-ordered skill library driving a continuous urban motion planner, and pairs fixed-seed counterfactual replays to isolate how a single rule edit alters outcomes across thousands of street encounters.

\subsection{Learning and control for urban navigation}

Visual navigation models learn cross-embodiment goal following from large trajectory corpora~\citep{GNM,ViNT}, capture multimodal paths through generative diffusion~\citep{DiffusionPolicy,NoMaD} and rank candidate motions with learned value functions~\citep{NavDP,XNavDP}.
On urban sidewalks, web-scale walking videos~\citep{CityWalker}, model-based relabeling~\citep{MBRA} and human-preference alignment~\citep{S2E,SocialNav,FlowPilot} supply dense supervision for moving naturally among pedestrians.
A complementary line of research leverages foundation language models to ground high-level skills~\citep{SayCan}, follow landmark instructions~\citep{LMNav}, query spatial semantic maps~\citep{VLMaps} or narrate navigation decisions~\citep{NavGPT}.
Because online inference delay becomes critical when a pedestrian steps into an active path, recent visuomotor and vision language architectures predict actions directly~\citep{OpenVLA}, decouple semantic navigation from legged locomotion~\citep{NaVILA}, stream context asynchronously~\citep{StreamVLN,NavGPT3} or pair a slow visual reasoner with a fast action expert as in the ABot family~\citep{ABotN0,ABotN1}.
At the opposite extreme, reactive local planners adjust motion at every control step by scoring velocities~\citep{DWA}, enforcing reciprocal collision constraints~\citep{ORCA} or sampling optimal controls~\citep{MPPI}, yet they lack persistent semantic memory for traffic rules.
CoCo bridges these two regimes by shifting language-model reasoning offline to refine explicit conduct skills that constrain a control-rate local planner with zero online model latency.

\subsection{Interactive evaluation of social navigation}

Static street imagery~\citep{StreetLearn} and recorded real-world demonstrations~\citep{SCAND,UrbanNav} preserve the exact visual sequence experienced along one historical trajectory, but they cannot reveal how pedestrians or vehicles would react if a revised policy arrived at a crossing a second earlier.
Measuring counterfactual timing therefore requires closed-loop simulation in which all road users share an interactive clock.
Existing interactive platforms advance this goal for indoor human-robot cohabitation~\citep{Habitat3}, urban autonomous driving~\citep{CARLA}, continuous indoor-to-outdoor transitions~\citep{NavVerse} and reactive sidewalk crowds~\citep{SidewalkBench}.
However, prior suites rarely hold identical initial street states fixed while systematically varying route-guidance granularity and attributing failures to fine-grained conduct violations.
CityNav fills this gap by combining deterministic shared-clock replay across three guidance tracks with event-level diagnostics that cleanly separate route-finding errors from right-of-way, signal and social compliance violations.

\section{Code of Conduct}\label{sec:method}

Given streaming onboard observations $o_t$ and persistent state $z_{t-1}$, Code of Conduct (CoCo) computes control-rate commands $a_t$ by pairing discrete, inspectable code functions that exclude inadmissible behaviors with a continuous local motion planner.
Reflecting human social conduct, where most smooth paths remain permissible and violations occur along discrete boundaries, our architecture spans four coupled stages in Fig.~\ref{fig:architecture}.
We formalize admissible motion sets as continuous domains minus discrete exceptions in Section~\ref{sec:conduct}, map observations into persistent state in Section~\ref{sec:state}, compose ordered skills into bounded planner parameters in Section~\ref{sec:skills} and run safety-shielded arc selection in Section~\ref{sec:motion}.
Finally, Section~\ref{sec:revision} details LLM-driven offline self-improvement with paired-replay gating, and Section~\ref{sec:reach} derives the behavioral reach of any single source edit.

\subsection{Admissible motions and event signatures}\label{sec:conduct}

Fix a planning horizon and an initial street configuration, including the latent intentions of nearby road users.
Let $h$ denote the realized interaction history and $\tau$ denote a candidate command sequence drawn from a common trajectory domain $\mathcal T$.
Under a fixed realization of future street disturbances, distinct commands induce distinct responses from surrounding traffic and pedestrians.
Let $e_j(h,\tau)$ indicate whether executing $\tau$ after $h$ triggers event $j$, and let $\mathcal H$ index critical events including physical infeasibility.
We formalize social conduct through two coupled objects,
\begin{equation}\label{eq:conduct}
  \mathcal A(h)=\mathcal T\setminus
  \bigcup_{j\in\mathcal H}\{\tau\in\mathcal T\mid e_j(h,\tau)=1\},
  \qquad \sigma_h(\tau)=\big(e_j(h,\tau)\big)_j .
\end{equation}
Here $\mathcal A(h)$ collects all continuations free of critical failures, whereas the full event signature $\sigma_h(\tau)$ further distinguishes admissible motions that incur different soft penalties.
In a continuous family of commands, the preimage of a single signature can split into multiple disconnected components, such as passing to the left or right of a pedestrian with physical contact separating the two modes.
CityNav allows us to probe these admissible sets directly across parameterized low-dimensional feedback families under identical street disturbances.

\Needspace{6\baselineskip}
\independent{\textbf{Local freedom and discrete exceptions.}}
Suppose a motion family indexed by $\theta$ is evaluated through a finite set of threshold tests $e_j=\mathbf 1\{g_j(\theta)\leq 0\}$, where each margin function $g_j$ measures quantities such as minimum approach clearance minus a safety buffer.
Whenever every $g_j$ is $L_j$-Lipschitz on a local neighborhood, any perturbation satisfying
\begin{equation}\label{eq:margin}
 \|\Delta\theta\| < \min_{j:L_j>0}\frac{|g_j(\theta)|}{L_j}
 \quad\Longrightarrow\quad \sigma_h(\theta+\Delta\theta)=\sigma_h(\theta)
\end{equation}
preserves the complete event signature, because each nonconstant margin changes by strictly less than its distance to zero.
This local invariance explains how a single discrete rule can safely govern a continuum of smooth trajectories while offering zero radius right at a decision boundary.
When a reactive pedestrian abruptly reverses direction, local smoothness can break down, so we also measure empirical signature stability directly.

\independent{\textbf{An equivalence on histories.}}
Consider a state abstraction $z(h)$ used to evaluate event queries across candidate continuations.
Define two histories as conduct-equivalent, written $h\sim h'$, whenever $\sigma_h(\tau)=\sigma_{h'}(\tau)$ holds for every continuation $\tau\in\mathcal T$.
Exact event prediction is achievable precisely when every preimage of $z$ lies inside a single equivalence class, since necessity follows by querying a separating continuation and sufficiency follows by evaluating any representative history.
A stop sign supplies a concrete witness of this requirement.
Two robots can arrive at an entrance with identical pose, velocity and forward image, yet one already completed a full stop earlier while the other merely decelerated.
If their shared state collapses both histories with conditional probabilities $p$ and $1-p$, even an optimal predictor errs with probability at least $\min(p,1-p)$, forcing a cautious policy to spend extra time stopping unnecessarily on both approaches whenever the history distinction is lost.

\begin{figure}[!ht]
  \plot{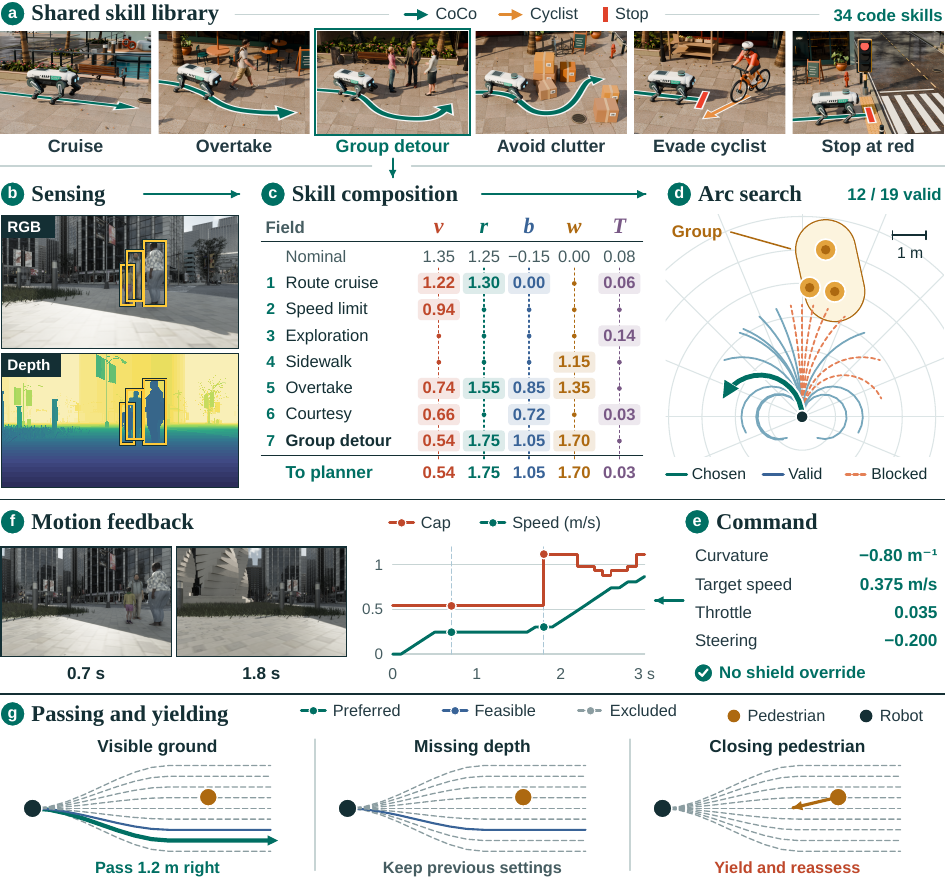}
  \caption{\textbf{Priority-ordered skill composition converts persistent state into feasible planner constraints.} Panel (a) highlights six of CoCo's 34 skills. In panels (b) through (f), seven active skills update speed cap $v$, social radius $r$, lateral bias $b$, corridor slack $w$ and exploration temperature $T$, while dots carry values forward and the planner selects among 12 arcs. Panel (g) contrasts passing and yielding from fixed starting poses.}
  \label{fig:architecture}
\end{figure}

\independent{\textbf{From a specification to a policy.}}
This equivalence criterion characterizes exactly which historical facts a policy state must preserve for a given set of conduct queries.
Because onboard sensors provide only partial observations and enumerating all street continuations would require an exact multi-agent world model, CoCo estimates the targeted distinctions required by its active skill library.
Rather than commanding actuators directly, each skill narrows the planner's search space, shifts relative trajectory costs or requests a stop.
As traced in Fig.~\ref{fig:architecture}, this design tracks an encounter from group detection through the turn that updates speed limits.

\subsection{From observations to rule conditions}\label{sec:state}

An effective navigation state must retain any street fact for as long as it governs upcoming admissibility tests.
CoCo therefore maintains local free-space geometry, multi-object tracks of nearby road users, route progress and crossing-approach status via a recursive state update,
\begin{equation}\label{eq:state}
  z_t = F(z_{t-1},o_t,a_{t-1}),\qquad
  o_t = (I_t,D_t,L_t,\hat{x}_t,g_t),
\end{equation}
where $I_t$ and $D_t$ denote color and metric depth images, $L_t$ is a planar range scan, $\hat{x}_t$ captures robot odometry and inertial motion, and $g_t$ provides the active route or point goal.
An environment-specific input adapter populates $o_t$ strictly from onboard sensors, keeping privileged simulator geometry, ground-truth actor identities and oracle traffic signal states inaccessible to the policy throughout execution.

\independent{\textbf{Where to stop.}}
Regulatory signage frequently stands several meters past the physical boundary where a robot must halt, so single-frame detection alone cannot specify the stopping point.
CoCo fuses open-vocabulary visual detections from Grounding DINO~\citep{GroundingDINO} with photometric cues for crosswalk paint and illuminated signal lamps, then tracks the near entrance edge across frames using odometry.
Repeated observations of a closer edge tighten the estimated stop line $s_{\rm stop}$ toward the robot, while a confirmed stop sign persists in memory even as the robot turns toward the intersection.
At signalized crossings, the estimator prioritizes pedestrian signal faces and discriminates amber lamps by their luminous core to avoid confusion with static colored signage.

\independent{\textbf{Where to walk.}}
Spatial traversal estimation adapts smoothly to the granularity of the available goal specification.
Under route guidance, CoCo maintains a rolling local distance field augmented by planar range openings to gauge free corridor space ahead.
Under point-goal navigation without a reference route, it incrementally fuses posed depth scans into an online occupancy grid searched with A*~\citep{AStar}.
Outdoors, semantic surface segmentation instantiated with Mask2Former trained on Mapillary Vistas~\citep{Mask2Former,MapillaryVistas} supplies class probabilities for sidewalks, crosswalks, curbs and roadways, accumulating road and crosswalk evidence separately so fresh near-field road observations overwrite stale crossing estimates when paint is absent.
Because long crossings often extend beyond reliable depth range, we align roadway estimates with principal crosswalk orientations and fill unobserved interior gaps to prevent diagonal shortcuts.
Let $c(q)$ denote the semantic traversal cost of grid cell $q$, and let $P$ and $H$ denote estimated pedestrian and hazardous roadway cells.
On streets with established sidewalks, the directed transition cost from cell $p$ to cell $q$ is
\begin{equation}\label{eq:edge}
  C(p,q)=\ell(p,q)c(q)+\lambda\,\mathbf{1}\{p\in P,\ q\in H\},
  \qquad c_{\rm walk}<c_{\rm cross}<c_{\rm unknown}<c_{\rm road},
\end{equation}
\begingroup\widowpenalty=10000\relax where $\ell(p,q)$ is the grid step length and $\lambda>0$ penalizes stepping from pedestrian space into a traffic lane.
Because the penalty is strictly directed, returning from a roadway back onto a sidewalk incurs no extra cost after an accidental departure.
Additional boundary costs near curbs and crosswalk margins bias search toward corridor interiors, while indoor navigation relies on symmetric wall clearance to center trajectories through doorways.\par
\endgroup

\independent{\textbf{Passages in space and time.}}
A static gap beside a pedestrian can appear ample at the current instant yet close completely before the robot arrives.
Along a straight sidewalk with local route tangent $\mathbf t$ and left normal $\mathbf n$, consider shifting laterally from current position $x$ by offset $d$ over longitudinal advance $s$ using a smooth ramp $\phi(s)$ that rises monotonically from zero to one and then plateaus.
Evaluating robot and actor bodies synchronously up to a finite prediction horizon $T_{\rm hor}$ yields the spatio-temporal clearance margin,
\begin{equation}\label{eq:passage}
  x_d(s)=x+s\mathbf t+d\phi(s)\mathbf n,\qquad
  m_d=\min_{i,s}\left(\bigl\|x_d(s)-p_i-u_i\,t(s)\bigr\|-r-r_i\right),
\end{equation}
where $r$ and $r_i$ denote the radii of the robot and actor $i$, $(p_i,u_i)$ are the tracked position and velocity of actor $i$, and $t(s)\le T_{\rm hor}$ maps forward distance to arrival time at the estimated travel speed.
By comparing synchronized positions rather than instantaneous snapshots, this formulation cleanly distinguishes a pedestrian vacating a gap from one closing into it at identical speed along the same active sidewalk corridor.

\independent{\textbf{Ground beneath the body.}}
Planar range scans can report clear air directly above a curb drop or recessed hazard, making horizontal clearance alone unsafe for wide detours.
CoCo therefore projects lateral traces spanning the center and outer edges of the robot footprint into metric depth $D_t$ along each candidate shift $x_d(s)$, yielding a binary ground-support indicator $g_d\in\{0,1\}$ that holds only when all footprint traces exhibit consistent support near the expected ground plane.
When $g_d=1$ and no tracked actor is closing along the current course, the permissible lateral reach expands from a conservative bound $d_{\rm base}$ to an extended bound $d_{\rm ext}$.
This asymmetric gating caps excursions away from the reference route while always preserving return shifts back toward the centerline.

\subsection{Composing routine behavior and exceptions}\label{sec:skills}

To keep social rules transparent inside the high-frequency control loop, CoCo expresses each behavioral intervention as a self-contained skill function mapping the estimated state $z_t$ and incoming planner parameters to updated constraints.
All skills communicate through a typed parameter bus $\mathcal U$ covering continuous limits, spatial preferences and discrete control flags, leaving continuous feasibility and steering synthesis entirely to the motion planner.

\independent{\textbf{Ordered updates.}}
Let $\mathcal S=(f_1,\ldots,f_M)$ denote the ordered skill library arranged by increasing priority.
At every control step, the controller initializes a fresh nominal parameter vector $\mathbf u^{(0)}_t$ and passes it sequentially through all enabled skills,
\begin{equation}\label{eq:bus}
  \mathbf u_t^{(m)}=\Pi_{\mathcal U}\!\left(f_m(z_t,\mathbf u_t^{(m-1)})\right),
  \qquad m=1,\ldots,M,\qquad \mathbf u_t=\mathbf u_t^{(M)},
\end{equation}
where inactive skills act as the identity map and $\Pi_{\mathcal U}$ projects every field back into its admissible range.
Different parameter fields follow distinct composition semantics across priorities.
Speed caps compose monotonically via successive minima so a pedestrian-density or crossing skill can only tighten an upstream cruise limit, whereas higher-priority exception skills can overwrite a lateral bias or assert a full stop.
Starting from fresh nominal parameters $\mathbf u^{(0)}_t$ at every step guarantees immediate responsiveness, because once a red signal turns green the crossing stop disappears while any nearby pedestrian rule remains active.

\independent{\textbf{Choosing between passing and waiting.}}
Let $\mathcal D_t$ denote the candidate lateral shifts satisfying the current lateral reach, static clearance, ground support and predicted separation constraints.
Writing $b_d$ for the resulting route offset and $b^-$ for the persisted passing preference when route heading remains stable, the passing skill selects the shift minimizing
\begin{equation}\label{eq:passing}
  J_{\rm pass}(d)=
  \alpha d^2+\beta b_d^2+\gamma(b_d-b^-)^2+
  \eta(1-g_d)d^2+\rho_d+\lambda_c[c_\star-c_d]_+^2+\lambda_m[m_\star-m_d]_+^2 ,
\end{equation}
where $[a]_+=\max(a,0)$, $c_d$ measures static obstacle clearance, $\rho_d$ aggregates semantic surface cost, and nonnegative weights $(\alpha,\beta,\gamma,\eta,\lambda_c,\lambda_m)$ balance displacement, continuity, unsupported ground risk and preferred clearance buffers $(c_\star,m_\star)$.
Dropping the continuity term $\gamma(b_d-b^-)^2$ once $b^-$ expires prevents stale detours from persisting after a turn, while the selected offset biases subsequent arc selection within physically feasible motions.

The complementary yielding skill resolves the converse decision whenever an actor closes on the current path.
If no shift in $\mathcal D_t$ maintains predicted separation above a safety threshold $m_{\rm min}$ while stall time remains below a patience limit $\tau_{\rm yield}$, the skill requests a temporary stop and re-evaluates it on the next frame.
As illustrated in panel (g) of Fig.~\ref{fig:architecture}, visible ground support allows the robot to choose a clean pass on the right, whereas removing depth narrows available options below $m_{\rm min}$ so the passing skill leaves earlier settings untouched and an approaching pedestrian triggers an immediate yield until an admissible passing gap reopens ahead.

\independent{\textbf{Execution and inspection.}}
Before entering the active library, every skill undergoes static abstract-syntax-tree verification and runs inside a sandboxed runtime that bounds per-step compute and isolates execution faults.
At each control cycle, the runtime records which skills fired, the composed parameter vector $\mathbf u_t$, candidate trajectory arcs and any safety-shield trigger.
This structured audit trail cleanly separates perception errors, such as a mislocalized stop line, from rule-execution errors in which the library failed to act on an accurate state estimate.
Appendix~\ref{apdx:skills} catalogs the complete library in execution order, while Appendix~\ref{apdx:impl} details perception settings.

\subsection{Trajectory selection and recovery}\label{sec:motion}

To convert the composed parameter vector $\mathbf u_t$ into smooth commands, the local planner evaluates a lattice of circular arcs spanning varied curvatures and lookahead horizons.
Each candidate arc $\tau$ is scored against depth returns, the rolling occupancy map and constant-velocity predictions of tracked pedestrians and vehicles, extrapolating the terminal tangent to reject passages that appear open near the robot yet pinch shut farther ahead.
Route-tracking costs adapt to corridor width by permitting free lateral adjustment inside wide sidewalks while penalizing boundary excursions and correcting centerline drift under precise path guidance across narrow urban crossings.

\independent{\textbf{Choosing a branch.}}
Let $J_t(\tau)$ denote the composite trajectory cost combining route tracking, obstacle clearance, curvature smoothness and a taboo penalty against revisiting recent dead ends, and let $J_t^\star$ be the minimum cost over all feasible arcs.
The exploration pool $\mathcal P_t$ collects feasible arcs meeting clearance and corridor bounds within a cost margin of $J_t^\star$, further restricting curvature jumps in open space.
When exploration is active at temperature $T_t>0$, the planner samples a trajectory branch according to
\begin{equation}\label{eq:sample}
  p_t(\tau)=
  \frac{\mathbf{1}\{\tau\in\mathcal P_t\}\exp(-(J_t(\tau)-J_t^\star)/T_t)}
       {\sum_{\xi\in\mathcal P_t}\exp(-(J_t(\xi)-J_t^\star)/T_t)} .
\end{equation}
Once a branch is chosen, a temporary commitment penalty favors maintaining its curvature while it remains competitive, curbing oscillatory left-right switching around symmetric obstacles.
Because feasibility and dynamic clearance are still re-checked at every step, a pedestrian entering the active arc immediately triggers reselection.

\Needspace{4\baselineskip}
\independent{\textbf{Distinguishing waiting from a stall.}}
Urban navigation must separate legitimate regulatory pauses from physical deadlocks.
A commanded hold for a red light, closed crossing or stop sign therefore pauses the stall accumulator $\tau_{\rm stall}$, whereas minimal progress beside a stationary obstruction continues accumulating blockage evidence.
Once $\tau_{\rm stall}$ exceeds the recovery threshold, the planner checks rear clearance, nearby moving actors and crossing status before permitting in-place realignment or a brief reverse maneuver, and under sparse guidance it may also re-index the active route segment against nearby corners to safely restore forward progress.

\independent{\textbf{Checking the command.}}
Independent of skill priority ordering, a kinematic \concept{safety shield}~\citep{Shielding} audits the selected command against fresh range scans, closing velocities, tracked agents and crossing-hold flags, overriding speed or applying full braking whenever an imminent hazard arises.
When a stationary pedestrian blocks one flank, the shield can maintain zero forward speed while requesting a cautious turn toward the clear side once lateral space and adjacent traffic are verified, and if a close pedestrian exits the camera field of view it holds the brake briefly until fresh clearance arrives.
Finally, a lightweight output adapter maps the shielded command into throttle, steering and braking signals on CityNav or a short local waypoint sequence for point-goal benchmarks.

\subsection{Recursive self-improvement of the policy library}\label{sec:revision}

Offline skill improvement is intrinsically coupled to policy behavior because the current library controls which streets and encounters appear in its own training rollouts.
A robot that collides with a cyclist before reaching an intersection never observes the pedestrian queue waiting beyond it, whereas adding an evasion rule exposes that queue for the first time.
CoCo therefore treats the incumbent library $\mathcal S_k$ simultaneously as the editable artifact and the behavior policy inducing the encounter distribution for round $k$ of recursive self-improvement (RSI).

\independent{\textbf{What persists across rounds.}}
Let $\mathcal S_k$ denote the incumbent skill source at round $k$, and let $R_k$ maintain a rolling memory of recently rejected edits.
Running $\pi_{\mathcal S_k}$ over training batch $\mathcal D_k$ yields full trajectories annotated with observations, commands, event flags and intervening skill identities, which a summarizer $C$ distills into compact diagnostic evidence $E_k$.
Conditioned on the fixed interface specification $\mathcal I$, incumbent source $\mathcal S_k$, distilled traces $E_k$ and rejection history $R_k$, an offline coding model $M$ proposes a localized edit $\Delta_k$,
\begin{equation}\label{eq:recursion}
  E_k=C\!\left(\operatorname{Run}(\pi_{\mathcal S_k},\mathcal D_k)\right),\qquad
  \Delta_k\sim M(\,\cdot\mid \mathcal I,\mathcal S_k,E_k,R_k) .
\end{equation}
Each proposal targets a single named skill by introducing a new function or replacing an existing body, specifying its activation predicate, parameter updates and priority rank so a single revision can govern both trigger scope and downstream composition.
Although the state distribution shifts across rounds as in sequential imitation~\citep{DAgger}, trace attribution tells the proposer exactly which skills fired or remained silent before each violation.
By grouping failures by termination cause alongside successful runs that incurred high social intrusion, the summarizer exposes both missed triggers and overly intrusive maneuvers before syntax-checked candidates advance to paired replay.

\independent{\textbf{Deciding what to inherit.}}
On a fixed validation set $\mathcal V$, let $B(\mathcal S)$ denote the subset of journeys completed safely and let $V(\mathcal S)$ denote the composite utility combining arrival, path efficiency and safety metrics defined in Appendix~\ref{apdx:protocol}.
A candidate library $\widetilde{\mathcal S}$ replaces incumbent $\mathcal S_k$ only when paired replays on identical seeds satisfy both a minimum utility gain $\delta$ and a regression budget $b$,
\begin{equation}\label{eq:gate}
 V(\widetilde{\mathcal S})-V(\mathcal S_k)\geq\delta,\qquad
 \left|B(\mathcal S_k)\setminus B(\widetilde{\mathcal S})\right|\leq b .
\end{equation}
Under zero loss budget $b=0$ and deterministic replays, solved journey sets expand monotonically by construction, while $V$ still rewards safety improvements such as lower personal-space exposure at fixed arrival counts.
Tracking set differences $B(\mathcal S_k)\setminus B(\widetilde{\mathcal S})$ explicitly prevents hidden task swapping in which a candidate gains one journey only by breaking another.
As summarized in Algorithm~\ref{alg:revision}, accepted edits immediately generate experience for the next round, whereas rejected candidates revert cleanly and append their target skill, score delta and lost task identifiers to $R_k$ so subsequent offline proposals avoid repeating unsuccessful source code edits.

\begin{algorithm}[!ht]
\caption{Policy RSI with persistent source, recent rejection history and paired evaluation on fixed journeys}
\label{alg:revision}
\begin{algorithmic}[1]
\Require Initial library $\mathcal S$, validation journeys $\mathcal V$, proposer $M$, interface $\mathcal I$, thresholds $\delta,b$
\State $(V,B)\gets\textsc{Replay}(\mathcal S,\mathcal V)$, \quad $R\gets\emptyset$
\For{each training batch $\mathcal D_k$}
  \State $E\gets C(\textsc{Run}(\pi_{\mathcal S},\mathcal D_k))$
  \State $\Delta\gets\textsc{ProposeAndCheck}(M,\mathcal I,\mathcal S,E,R)$
  \If{$\Delta$ fails the bounded repair procedure}
     \State \textbf{continue}
  \EndIf
  \State $\widetilde{\mathcal S}\gets\textsc{Apply}(\mathcal S,\Delta)$
  \State $(\widetilde V,\widetilde B)\gets\textsc{Replay}(\widetilde{\mathcal S},\mathcal V)$
  \If{$\widetilde V-V\geq\delta$ and $|B\setminus\widetilde B|\leq b$}
    \State $(\mathcal S,V,B)\gets(\widetilde{\mathcal S},\widetilde V,\widetilde B)$
  \Else
    \State $R\gets\textsc{Recent}(R,\Delta,\widetilde V-V,B\setminus\widetilde B)$
  \EndIf
\EndFor
\State \Return $\mathcal S$
\end{algorithmic}
\end{algorithm}
\FloatBarrier

\subsection{The behavioral scope of a local edit}\label{sec:reach}

While a single function is a clean syntactic unit of revision, assessing its behavioral impact requires a comparison measure that remains valid even when the visited state distribution shifts.
Consider a paired replay of incumbent policy $\pi$ and edited policy $\pi'$ initialized from the same street state under an identical random tape for both planner sampling and surrounding traffic over a fixed horizon, padding terminated runs with an absorbing state.
Let $G$ denote a triggering predicate outside which $\pi$ and $\pi'$ produce identical outputs and internal state updates whenever their inputs and memories coincide, noting that when an edit strictly narrows a skill the original trigger already serves as $G$.
Along the incumbent rollout, let $N_G$ count steps where $G$ holds, let $T_G$ be the first such step and let $T_a$ be the first step at which commands sent to the simulator diverge, setting missing occurrences to $+\infty$.
Writing $D=\{T_a<\infty\}$ and letting $Y,Y'\in[0,1]$ denote journey-level scores under the two policies yields the following bound.

\begin{proposition}[First disagreement]\label{prop:scope}
We have $T_G\le T_a$ and the following bound on the expected effect
\begin{equation}\label{eq:reach}
 \big|\mathbb E[Y'-Y]\big|\leq \Pr(Y'\neq Y)\leq\Pr(D)
 \leq \Pr(N_G>0)\leq\min\{1,\mathbb E[N_G]\}.
\end{equation}
\end{proposition}
\begin{proof}
Until the first occurrence of $G$, equal inputs and memories produce equal commands and updates.
The shared disturbances then give equal next observations, so induction gives the first inequality in time.
Even after activation, the street histories agree until a command changes.
Thus a changed score requires a disagreement, and a disagreement requires at least one occurrence of $G$.
Taking expectations of $|Y'-Y|\leq\mathbf 1\{Y'\neq Y\}$ and $\mathbf 1\{N_G>0\}\leq N_G$ gives the first and last bounds on the change in expected score.
\end{proof}

\Needspace{7\baselineskip}
For binary journey success, let $p_+$ and $p_-$ denote the conditional probabilities of gaining and losing a safe arrival given command divergence $D$.
Whenever the conditioning events have positive probability, the expected change in success rate factors exactly into three interpretable stages,
\begin{equation}\label{eq:split}
 \mathbb E[Y'-Y]=
 \underbrace{\Pr(N_G>0)}_{\text{opportunity}}\,
 \underbrace{\Pr(D\mid N_G>0)}_{\text{command changes}}\,
 \underbrace{(p_+-p_-)}_{\text{net effect after divergence}} .
\end{equation}
Each factor maps directly onto a distinct stage of offline evaluation.
The opportunity rate $\Pr(N_G>0)$ is observable from existing incumbent traces prior to proposing any edit, whereas the command-divergence factor $\Pr(D\mid N_G>0)$ reflects interaction with other skills in Eq.~\ref{eq:bus} because a stricter pedestrian speed cap can mask a relaxed corner limit.
By contrast, the net post-divergence effect $(p_+-p_-)$ generally requires closed-loop replay because any command change alters future street observations and surrounding traffic responses.

This factorization carries an immediate consequence for curating self-improvement experience.
A boundary rule that triggers once on every journey of length $H$ accounts for only $1/H$ of all control steps yet exposes every single trip to its edit, whereas a rule active continuously on just one of $H$ journeys shares the identical activation rate while affecting at most a single outcome.
Experience archives ranked purely by step-level activation frequency therefore conflate broad journey reach with isolated prolonged stalls on single routes.
\FloatBarrier

\section{The CityNav Benchmark for Outdoor Social Navigation}\label{sec:citynav}

Evaluating social conduct requires observing how pedestrians and vehicles react whenever a robot changes its timing or line of approach.
We introduce \textbf{CityNav}, an interactive outdoor social navigation benchmark comprising 2,800 tasks, a shared-clock street simulator and an event-level evaluator that tracks every encounter from start to finish.
Two controllers can reach the same curb along identically short paths while one yields cleanly to an approaching pedestrian and the other cuts across that person's path.
CityNav captures this behavioral distinction and enables deterministic paired replays of identical street scenes across controllers, robots and tracks.

\begin{figure}[!ht]
  \plot{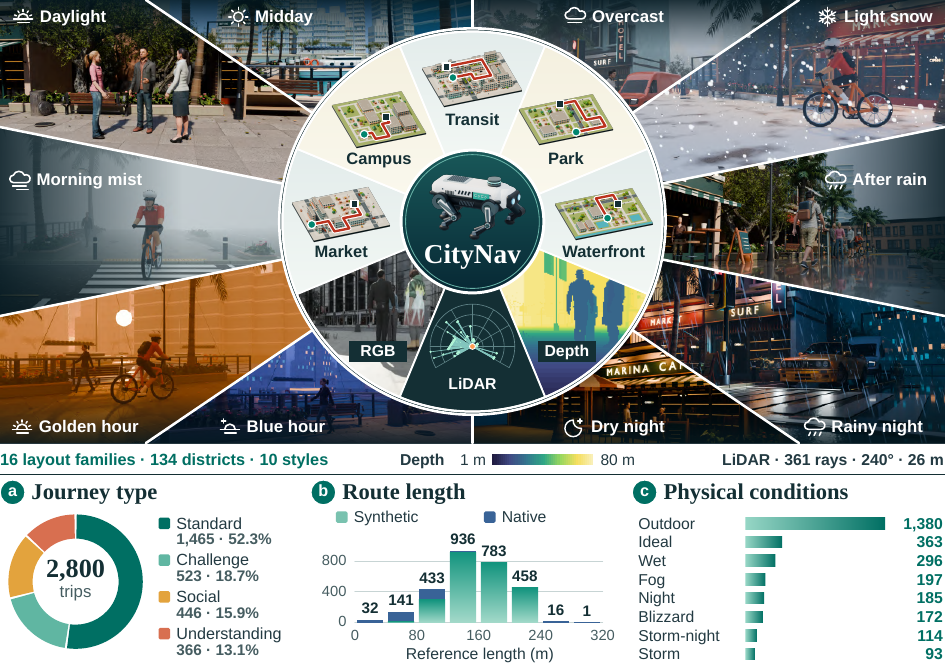}
  \caption{\textbf{Long routes and local sensing define the CityNav benchmark.} For 1,719 of the 2,800 journeys, the reference route spans 120 to 200 meters, far beyond the 26-meter LiDAR range shown here. The inner ring displays five district layouts with synchronized RGB, depth and LiDAR inputs, while ten staged views depict visual styles and panels (a) to (c) summarize task types, route lengths and physical domains.}
  \label{fig:citynav}
\end{figure}

\subsection{Tasks and district splits}\label{sec:build}

Each CityNav task defines a district layout, ordered checkpoints, a terminal goal, a time budget and a deterministic random seed.
Across all splits summarized in Fig.~\ref{fig:citynav}, reference routes span 427.6 km including repeated corridors, and 2,262 of the 2,800 episodes cross at least two distinct intersections so waiting for a crowd at one crossing shifts the vehicles encountered at the next.
The benchmark covers 134 districts spanning 16 layout families by uniting 127 procedural districts rendered in Unreal Engine with seven native CARLA districts~\citep{CARLA}.
Procedural districts allow targeted placement of encounters at turns and sidewalk bottlenecks, whereas native districts contribute irregular curbs, parked cars and the shortest street segments.
As organized in Tab.~\ref{tab:splits}, entire districts are assigned disjointly to train, validation and test splits, ensuring that all 500 test journeys evaluate generalization across all 16 layout families within 32 completely held-out districts never seen during training or tuning.

\begin{table}[!ht]
  \caption{CityNav task counts partitioned by held-out district splits. Guidance columns list the default track assigned to each journey, while difficulty columns stratify the identical episodes by route complexity and encounter density.}
  \label{tab:splits}
  \tbl
  \begin{tabular}{l*{9}{c}}
  \toprule
  \tablehead
  & & & \multicolumn{3}{c}{\textit{Guidance track}} & \multicolumn{4}{c}{\textit{Difficulty}}\\
  \tablehead
  Split & Districts & Episodes & A & B & C & Easy & Medium & Hard & Extreme\\
  \midrule
  Train & 87 & 2,000 & 1,009 & 769 & 222 & 204 & 722 & 678 & 396 \\
Validation & 15 & 300 & 137 & 106 & 57 & 31 & 112 & 112 & 45 \\
Test & 32 & 500 & 235 & 179 & 86 & 50 & 188 & 180 & 82 \\
\rowcolor{PlanBand} All & 134 & 2,800 & 1,381 & 1,054 & 365 & 285 & 1,022 & 970 & 523 \\
 
  \bottomrule
  \end{tabular}
\end{table}

\independent{\textbf{Four task types.}}
Standard journeys represent everyday urban errands such as commutes and sidewalk deliveries, whereas Challenge journeys inject severe disruptions including intersection gridlock, crowd surges and weather whiteouts.
Social and Understanding episodes jointly exercise 22 distinct encounter patterns along city streets.
Specifically, Social tasks evaluate interactive maneuvers such as merging into a pedestrian flow or overtaking slower walkers, whereas Understanding tasks require semantic scene interpretation, such as locating a legal crosswalk when heading straight toward the next waypoint would send the robot into live vehicle traffic.

\subsection{Street conditions and robot observations}

CityNav decouples visual appearance from underlying physical dynamics to support controlled stress testing.
Ten visual styles vary lighting and visibility from clear daylight to rainy nights, while eight physical domains modulate ground traction, sensor noise and actuation delay.
Holding a fixed route constant across these axes separates perceptual failures from kinematic ones, since reduced visibility delays red-signal recognition whereas degraded traction lengthens braking distance even after timely detection of the signal change.

Each robot profile specifies body dimensions and kinematic limits for a quadruped or humanoid platform, directly governing which sidewalk gaps are physically traversable and when the robot reaches each encounter.
Onboard observations comprise forward color imagery, metric depth, planar range scans, local odometry and inertial measurements with configurable extrinsics, rates and latencies.
Throughout every episode, privileged map geometry, oracle actor identities and ground-truth traffic signal states remain strictly hidden from the navigation policy.

\subsection{Three levels of route guidance}\label{sec:tracks}

\begin{figure}[!htbp]
  \plot{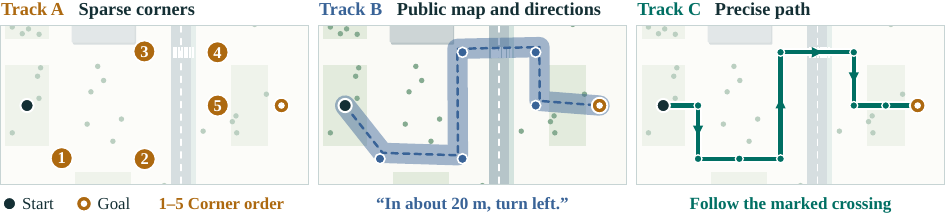}
  \caption{\textbf{Three guidance tracks vary route information while keeping the street identical.} The pale street overlays in Tracks A and C provide visual reference only, whereas Track B supplies a static street map and turn instructions alongside corner goals to the robot throughout the crossing approach.}
  \label{fig:guidance}
\end{figure}

Because default track assignments in Tab.~\ref{tab:splits} vary in route composition and difficulty, CityNav permits switching guidance levels while holding the underlying street, population and seed fixed.
Fig.~\ref{fig:guidance} contrasts all three tracks on an identical crossing approach, highlighting that even when Track C specifies an exact path across the roadway, the robot remains fully responsible for deciding when entering the crossing is admissible.

\independent{\textbf{Track A. Sparse corners.}}
The policy receives only widely spaced corner goals situated on pedestrian ground, so between consecutive corners it must identify marked crosswalks purely from onboard perception.
Even when the upcoming goal rests on a sidewalk, following a direct line frequently cuts illegally across a vehicle lane.

\independent{\textbf{Track B. Public map and directions.}}
Alongside sparse corner goals, the policy receives a static public street map, a coarse navigable corridor and turn instructions situating the robot relative to blocks and buildings.
Within that corridor, the policy must still select an exact line and rely on onboard sensors to handle dynamic traffic.

\independent{\textbf{Track C. Precise path.}}
The reference trajectory traces both the sidewalk centerline and the painted crosswalk geometry across intersections.
Even with precise geometric guidance, the controller must determine when to step off the curb and how far to deviate laterally to yield space to crossing pedestrians.

\subsection{Interactive evaluation protocol}\label{sec:events}

Every episode initializes the district layout, checkpoint itinerary and surrounding traffic state deterministically from the task manifest.
The robot outputs continuous throttle, steering and braking commands while a shared 20~Hz clock advances the robot, pedestrians, cyclists, vehicles and traffic signals jointly.
Under the default protocol, the simulator clock pauses during policy inference so diverse controllers can be compared at identical control frequency, while an optional real-time mode holds the prior command across late ticks to measure latency.

\independent{\textbf{Scoring an encounter.}}
Throughout each journey, the evaluator monitors 17 structured event classes divided into ten critical failures and seven soft conduct penalties.
Any critical event, including collisions, entering against a red light or jaywalking outside a marked crossing, immediately disqualifies a safe arrival, whereas soft events such as speeding, failure to yield or cutting through pedestrian groups deduct safety points.
Because the evaluator tracks temporal state such as completed stop-sign holds and time spent splitting a crowd, Appendix~\ref{sec:family} can directly map how these event judgments shift with approach speed, timing and lateral clearance.

\subsection{Success and diagnostic metrics}\label{sec:scoring}

\independent{\textbf{Safe arrival and path efficiency.}}
A journey counts as a safe success when the robot visits all checkpoints in sequence, reaches the terminal goal within budget, triggers zero critical events and retains at least 70 of 100 safety points.
Writing $s_i\in\{0,1\}$ for safe arrival on episode $i$, $l_i$ for reference route length and $d_i$ for executed travel distance, we compute safe success rate (SR) and success weighted by path length (SPL)~\citep{SPL} across $N$ journeys as
\begin{equation}\label{eq:metrics}
  {\rm SR}=\frac{100}{N}\sum_{i=1}^{N}s_i,\qquad
  {\rm SPL}=\frac{100}{N}\sum_{i=1}^{N}s_i\frac{l_i}{\max(l_i,d_i)}.
\end{equation}

\independent{\textbf{Progress and termination.}}
Because a passive robot that remains stationary can avoid every critical event without completing a journey, we pair the zero-critical-event rate (ZCR) with mean route completion (Prog.) and the timeout rate (TOR).
Timeouts aggregate episodes exhausting time or step limits or halted without progress.

\independent{\textbf{Safety and social conduct.}}
Collision rate (CR) and pedestrian collision rate (Ped.) measure the percentages of journeys incurring any physical contact and any pedestrian contact, respectively, while SVR tracks traffic signal, stop-sign and restricted-access violations and JWR records unauthorized entries into motor lanes.
Personal space exposure (PS) integrates the duration spent inside each pedestrian's asymmetric personal zone, which extends farther ahead of a walker than behind, counting one second inside two overlapping zones as two person seconds and reporting the mean accumulated exposure across all evaluated test journeys.

\independent{\textbf{Computation.}}
To quantify runtime efficiency alongside navigation quality, we record mean computation time per decision in milliseconds within each episode and average across journeys, while Appendix~\ref{apdx:impl} defines the composite CityNav index and Appendix~\ref{apdx:full} reports complete per-metric evaluation breakdowns.
\FloatBarrier

\section{Experiments}\label{sec:experiments}

Our experiments investigate four core questions spanning interactive streets, real-world reconstructions and offline skill revision.
We first evaluate how CoCo compares with learned goal policies, reactive local planners and online language agents on CityNav in Section~\ref{sec:performance}, and test zero-shot transfer of the identical skill library to 3D reconstructions in ABotN-Bench in Section~\ref{sec:external}.
We then isolate the architectural value of closed-loop arc replanning between model calls in Section~\ref{sec:interface}, ablate passing, ground-support and recovery skills in Section~\ref{sec:ablation}, and analyze single-rule offline self-improvement and paired-replay behavioral reach in Sections~\ref{sec:rsi} and \ref{sec:effect}.

\subsection{Evaluation protocol and baselines}\label{sec:setup}

\independent{\textbf{CityNav protocol.}}
Every controller is evaluated on the Go2 quadruped across the identical 500 held-out test tasks and seeds, with CoCo running under cinematic lighting and the assigned episode weather.
Because the shared clock pauses during inference, we report decision computation time separately from street outcomes and summarize controller stopping rules in Appendix~\ref{apdx:full}.
Local planners, language agents and CoCo operate under each task's assigned guidance track, while Track A episodes supply uniform sparse corners across every family to enable matched-guidance comparison with learned policies across identical street initializations.

\independent{\textbf{Learned goal policies.}}
All learned baselines receive the next sparse corner as a local target and execute selected trajectories through a shared low-level tracker.
Specifically, CityWalker, MBRA and S2E-BC predict waypoints from histories of forward camera views~\citep{CityWalker,MBRA,S2E}, SocialNav additionally conditions on a natural-language conduct instruction~\citep{SocialNav}, FlowPilot predicts candidate paths jointly with travel speeds from image streams~\citep{FlowPilot}, and X-NavDP fuses depth with color to generate and rank candidate trajectories~\citep{XNavDP} along each approach.

\independent{\textbf{Local planners.}}
DWA samples forward and angular velocities to score progress and obstacle clearance~\citep{DWA}, whereas ORCA adjusts a goal-directed velocity to avoid predicted collisions with nearby moving agents~\citep{ORCA}.
Both controllers rely on planar range scans at every control step without semantic rule memory.

\independent{\textbf{Text agents.}}
Nine open-weight language models observe a structured summary containing goal bearing, robot velocity, LiDAR free space, nearby agent tracks, perceived signals and recent actions alongside a numbered menu of candidate waypoints.
Each model outputs a discrete waypoint and speed, or requests a wait, turn or reversal, querying every 0.8 seconds or earlier near obstacles and crossings while a tracker pursues that fixed target.

\independent{\textbf{Vision-language agents.}}
Ten visual-language backbones are evaluated under two contrasting control interfaces, both receiving a forward image annotated with numbered ground markers and the public street map on Track B.
The \emph{Direct} interface shares the fixed waypoint menu and open-loop tracker of the text agents, whereas \emph{Plan} decouples semantic intent from local geometry by outputting high-level modes, speed caps and lateral offsets that the arc planner replans against every incoming range scan between online model calls.

\independent{\textbf{CoCo.}}
Our policy pairs the exact same local arc planner with the 34 executable code skills documented in Appendix~\ref{apdx:skills}, recomposing all planner constraints at every control step with zero online language model calls.
Consequently, transient constraints such as a pedestrian yield expire the instant the planned arc clears, while the deployed library stays frozen during testing and edits run on separate development routes.

\subsection{Safe progress on CityNav}\label{sec:performance}

Across the 500 CityNav test journeys reported in Tab.~\ref{tab:citymain}, CoCo reaches 33.60\% safe success and 60.09\% route progress, outperforming the strongest online vision language agent, Qwen3.8-27B with Plan at 16.00\% safe success, by 2.10$\times$ while using only 27\% of its per-step computation time (69.69 ms versus 258.83 ms).
Crucially, both controllers share the exact same arc planner and sensor interface, so this 2.10$\times$ margin isolates the architectural advantage of control-rate skill composition over periodic model querying.
Whereas an online agent holds semantic decisions open-loop between 0.8-second queries and reacts belatedly when crowds shift, CoCo re-evaluates every predicate at 10~Hz, releasing brakes as soon as crossings clear and capping speed when actors close.

\begin{table}[!tbp]
  \caption{CityNav test performance across 38 navigation policies. Learned policies follow sparse corners while other controllers use the assigned guidance track, pairing identical visual backbones across Direct and Plan interfaces with mean computation time per control decision reported in milliseconds.}
  \label{tab:citymain}
  \widetbl{6.81pt}\renewcommand{\arraystretch}{1.025}
  \begin{tabular}{l*{10}{c}}
  \toprule
  \tablehead
  & \multicolumn{3}{c}{\textit{Navigation (\%)}} & \multicolumn{5}{c}{\textit{Safety and termination (\%)}} & \multicolumn{2}{c}{\textit{Exposure and cost}}\\
  \tablehead
  Policy & SR\up & SPL\up & Prog.\up & ZCR\up & CR\dn & Ped.\dn & SVR\dn & TOR\dn & PS\dn & ms\dn\\
  \midrule
  \policygroup{11}{GoalBand}{Learned goal policies}
CityWalker~\citep{CityWalker} & 1.2 & 1.18 & 14.01 & 4.6 & 72.4 & 17.8 & 12.0 & 3.4 & 3.38 & 78.39 \\
MBRA~\citep{MBRA} & 0.8 & 0.80 & 16.20 & 1.0 & 64.0 & 13.8 & 21.6 & 0.2 & 1.10 & 24.77 \\
S2E-BC~\citep{S2E} & 1.2 & 1.16 & 17.86 & 10.8 & 62.2 & 16.0 & 18.6 & 9.6 & 1.76 & 39.60 \\
X-NavDP~\citep{XNavDP} & 2.8 & 2.59 & 16.83 & 2.8 & 61.6 & 7.4 & 11.8 & 0.0 & 0.55 & 180.70 \\
SocialNav~\citep{SocialNav} & 0.0 & 0.00 & 4.38 & 1.0 & 80.4 & 7.2 & 3.2 & 1.0 & 0.50 & 102.04 \\
FlowPilot~\citep{FlowPilot} & 8.0 & 7.88 & 28.71 & 8.8 & 44.4 & 11.2 & 39.2 & 0.8 & 1.27 & 23.70 \\
\policygroup{11}{LocalBand}{Local planners}
DWA~\citep{DWA} & 7.2 & 7.05 & 30.73 & 28.8 & 19.4 & 1.2 & 44.0 & 21.6 & 8.86 & 9.20 \\
ORCA~\citep{ORCA} & 10.2 & 10.20 & 32.95 & 30.4 & 18.4 & 4.2 & 42.6 & 20.2 & 9.15 & 6.85 \\
\policygroup{11}{TextBand}{Text agents}
R1-Distill-Qwen-32B & 1.2 & 1.16 & 22.56 & 41.8 & 30.0 & 3.8 & 15.2 & 40.6 & 7.65 & 3551.17 \\
GLM-4-32B-0414 & 2.4 & 2.20 & 25.27 & 22.2 & 36.2 & 4.4 & 26.4 & 19.4 & 4.01 & 344.03 \\
Llama-3.1-8B & 0.0 & 0.00 & 17.40 & 13.6 & 45.6 & 5.8 & 19.8 & 13.6 & 1.76 & 134.70 \\
Llama-3.3-70B & 2.2 & 2.19 & 21.92 & 40.6 & 25.6 & 3.6 & 21.8 & 38.2 & 5.93 & 419.37 \\
Qwen2.5-7B & 0.0 & 0.00 & 14.05 & 20.4 & 39.8 & 2.6 & 17.4 & 20.4 & 4.16 & 126.74 \\
Qwen3-14B & 0.0 & 0.00 & 17.54 & 18.4 & 44.4 & 5.2 & 20.0 & 18.4 & 3.08 & 244.02 \\
Qwen3-30B-A3B & 0.2 & 0.20 & 17.29 & 13.6 & 45.8 & 4.6 & 19.4 & 13.4 & 2.39 & 88.15 \\
Qwen3-32B & 0.6 & 0.60 & 20.87 & 16.6 & 45.0 & 5.2 & 22.0 & 16.0 & 2.92 & 351.64 \\
Qwen3-8B & 0.2 & 0.20 & 16.02 & 15.4 & 40.8 & 3.6 & 18.4 & 15.0 & 2.47 & 147.84 \\
\policygroup{11}{DirectBand}{Vision--language agents (Direct)}
Qwen3.8-27B & 1.6 & 1.60 & 22.03 & 25.8 & 40.0 & 5.6 & 18.8 & 23.6 & 4.66 & 218.84 \\
Qwen3.5-4B & 0.4 & 0.40 & 17.67 & 31.8 & 36.4 & 4.0 & 12.4 & 31.4 & 4.17 & 82.69 \\
Qwen3.5-27B & 1.6 & 1.60 & 20.94 & 25.8 & 42.8 & 9.0 & 16.4 & 24.2 & 3.26 & 220.69 \\
Qwen3.5-9B & 0.2 & 0.20 & 18.52 & 18.8 & 42.0 & 6.0 & 17.4 & 18.4 & 1.97 & 133.46 \\
Qwen3.6-35B-A3B-FP8 & 1.2 & 1.20 & 19.32 & 21.0 & 42.8 & 7.4 & 18.2 & 19.4 & 2.48 & 81.56 \\
Gemma-3-27B-IT & 0.0 & 0.00 & 17.09 & 19.8 & 43.4 & 6.4 & 14.4 & 19.8 & 2.29 & 247.93 \\
Qwen2.5-VL-3B & 0.0 & 0.00 & 16.50 & 14.6 & 42.0 & 6.0 & 22.8 & 14.6 & 1.76 & 73.89 \\
Qwen3.5-0.8B & 0.0 & 0.00 & 7.86 & 24.4 & 40.8 & 2.8 & 7.6 & 24.4 & 1.80 & 42.30 \\
Qwen3.5-2B & 0.0 & 0.00 & 5.39 & 46.6 & 32.8 & 4.2 & 5.0 & 46.6 & 2.24 & 55.70 \\
Qwen2.5-VL-7B & 0.0 & 0.00 & 16.70 & 13.8 & 44.0 & 6.4 & 20.8 & 13.8 & 1.79 & 120.47 \\
\policygroup{11}{PlanBand}{Vision--language agents (Plan)}
Qwen3.8-27B & 16.0 & 15.99 & 38.60 & 37.0 & 26.0 & 10.4 & 28.8 & 20.4 & 4.73 & 258.83 \\
Qwen3.5-4B & 14.2 & 14.20 & 37.30 & 33.4 & 26.4 & 10.4 & 31.6 & 18.2 & 5.06 & 97.96 \\
Qwen3.5-27B & 12.8 & 12.80 & 37.99 & 36.8 & 26.0 & 9.6 & 27.8 & 21.8 & 5.98 & 254.91 \\
Qwen3.5-9B & 12.0 & 12.00 & 38.08 & 28.0 & 29.4 & 13.2 & 32.0 & 14.0 & 3.90 & 151.77 \\
Qwen3.6-35B-A3B-FP8 & 11.8 & 11.80 & 34.39 & 23.6 & 30.8 & 13.6 & 37.4 & 11.2 & 4.01 & 98.35 \\
Gemma-3-27B-IT & 11.6 & 11.60 & 33.60 & 36.8 & 27.0 & 11.2 & 28.2 & 24.0 & 4.91 & 275.59 \\
Qwen2.5-VL-3B & 11.0 & 11.00 & 33.97 & 29.4 & 28.4 & 12.0 & 34.0 & 17.8 & 3.87 & 86.90 \\
Qwen3.5-0.8B & 8.8 & 8.80 & 31.42 & 18.0 & 28.6 & 12.4 & 46.8 & 8.2 & 3.15 & 51.75 \\
Qwen3.5-2B & 8.4 & 8.40 & 31.69 & 18.0 & 27.2 & 11.0 & 46.6 & 8.8 & 3.35 & 73.86 \\
Qwen2.5-VL-7B & 3.2 & 3.20 & 17.07 & 78.4 & 12.0 & 3.4 & 5.8 & 74.6 & 5.48 & 135.05 \\
\policygroup{11}{CodeBand}{Code-only policy (ours)}
\rowcolor{TblOurs} \ours{CoCo} & \ours{33.6} & \ours{33.50} & \ours{60.09} & \ours{68.6} & \ours{17.6} & \ours{4.2} & \ours{8.4} & \ours{34.4} & \ours{16.59} & \ours{69.69} \\
 
  \bottomrule
  \end{tabular}
\end{table}

\Needspace{5\baselineskip}
\independent{\textbf{Architectural collapse of open-loop waypoint selection.}}
Every text agent and every Direct vision-language agent remains below 3\% safe success in Tab.~\ref{tab:citymain}, regardless of parameter scale from 0.8B to 70B.
This uniform failure stems from an architectural coupling rather than insufficient model capacity.
When a language model commits to a fixed world-frame waypoint, the downstream tracker continues driving toward that point even after a pedestrian steps across the path, turning query latency into collisions and violations as Section~\ref{sec:interface} analyzes.

\independent{\textbf{Decoupling goal tracking from right-of-way rules.}}
On matched Track A routes with uniform sparse goals in Tab.~\ref{tab:matched}, CoCo achieves 34.89\% safe success compared with 9.36\% for FlowPilot, the strongest learned policy tested, delivering a 3.73$\times$ improvement while cutting critical failures from 211 to 79 episodes.
Architecturally, end-to-end visuomotor policies such as FlowPilot and CityWalker entangle local trajectory geometry with regulatory compliance inside monolithic weights, so predicting smooth motion toward a far-side corner overrides rare stop-signal cues.
CoCo resolves this conflict by retaining the persistent route target while allowing priority-ordered conduct skills to suspend forward progress independently.
The same architectural contrast separates CoCo from reactive local planners in Tab.~\ref{tab:citymain}, where ORCA achieves a comparable collision rate (18.4\% versus 17.6\%) at minimal compute yet incurs signal and access violations over five times as often (42.6\% versus 8.4\% SVR) because velocity-space geometry lacks persistent semantic state for traffic signals and crosswalks.

\begin{table}[!htbp]
  \caption{Stratified CityNav test results for CoCo across guidance tracks, district sources and difficulty tiers. Static counts fixed-obstacle collisions, Collision covers all contacts, and rates are percentages.}
  \label{tab:strata}
  \tbl\setlength{\tabcolsep}{7pt}\renewcommand{\arraystretch}{1.04}
  \begin{tabular}{l*{7}{c}}
  \toprule
  \tablehead
  Group & Tasks & SR\up & SPL\up & Progress\up & Static\dn & Collision\dn & Timeout\dn\\
  \midrule
  \rowcolor{GoalBand!33!white} Track A & 235 & 34.89 & 34.88 & 58.54 & 14.89 & 19.15 & 31.06 \\
\rowcolor{GoalBand!33!white} Track B & 179 & 32.96 & 32.71 & 59.04 & 11.17 & 17.32 & 35.20 \\
\rowcolor{GoalBand!33!white} Track C & 86 & 31.40 & 31.38 & 66.48 & 4.65 & 13.95 & 41.86 \\
\groupsep
\rowcolor{TextBand!33!white} Native & 131 & 5.34 & 5.31 & 26.94 & 42.75 & 51.91 & 36.64 \\
\rowcolor{TextBand!33!white} Synthetic & 369 & 43.63 & 43.51 & 71.86 & 0.81 & 5.42 & 33.60 \\
\groupsep
\rowcolor{DirectBand!33!white} Easy & 50 & 42.00 & 42.00 & 64.40 & 8.00 & 8.00 & 42.00 \\
\rowcolor{DirectBand!33!white} Medium & 188 & 30.85 & 30.77 & 61.68 & 10.11 & 15.96 & 38.83 \\
\rowcolor{DirectBand!33!white} Hard & 180 & 38.89 & 38.76 & 60.70 & 13.33 & 18.33 & 30.00 \\
\rowcolor{DirectBand!33!white} Extreme & 82 & 23.17 & 23.03 & 52.46 & 14.63 & 25.61 & 29.27 \\
\groupsep
\rowcolor{PlanBand} All tasks & 500 & 33.60 & 33.50 & 60.09 & 11.80 & 17.60 & 34.40 \\
 
  \bottomrule
  \end{tabular}
\end{table}

\independent{\textbf{Two distinct failure regimes across urban maps.}}
Stratifying CoCo's performance in Tab.~\ref{tab:strata} reveals that residual failures split cleanly into two architectural regimes rather than uniform errors.
Nearly all static-obstacle collisions occur in native CARLA districts (42.75\% static collision versus 0.81\% in synthetic streets) where irregular curbs and parked cars challenge planar clearance estimation, whereas synthetic districts exhibit high safe success (43.63\%) alongside conservative timeouts (33.60\%).
Even on Track C, where precise paths remove routing ambiguity, timeouts exceed safe arrivals (41.86\% versus 31.40\%) and account for over half of CoCo's personal-space exposure, demonstrating that timely brake release matters as much as conservative braking.

\begin{figure}[!htbp]
  \plot{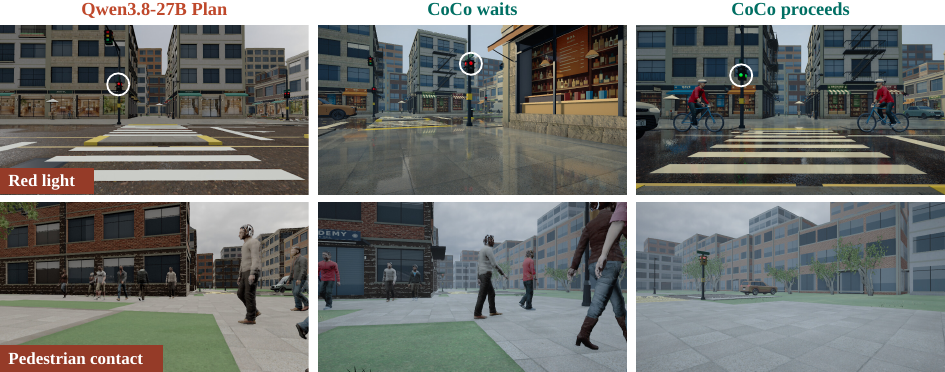}
  \caption{\textbf{Control-rate conduct rules prevent signal violations and crowd collisions on paired CityNav tasks.} Each row compares Plan and CoCo under identical seeds, showing Plan entering against a red light and colliding with walkers while CoCo waits and resumes safely, with white rings highlighting traffic signals.}
  \label{fig:citypairs}
\end{figure}

\Needspace{7\baselineskip}
\independent{\textbf{Persistent signal memory versus instantaneous scene appearance.}}
In the top row of Fig.~\ref{fig:citypairs}, the last cross-traffic vehicle clears the intersection while the pedestrian light remains red.
Because the online Plan agent evaluates the empty roadway visually without persistent signal-hold locking, it declares the crossing clear and commits an immediate red-light violation.
CoCo instead binds the crossing skill to a confirmed permissive signal state, holding the brake smoothly even after moving cars leave the field of view until the legal right of way turns green.

\independent{\textbf{Responsive brake release in dynamic crowds.}}
In the school crowd of the bottom row of Fig.~\ref{fig:citypairs}, the Plan agent oscillates across delayed queries, requesting a stop, then a left pass and finally nominal cruise speed just as a walker steps forward, resulting in contact.
CoCo halts at the perimeter of the group and resumes smoothly the moment tracked velocities open a verified passage, illustrating how control-rate constraint updates turn moving pedestrians into reliable, timely resume cues without waiting for an online query.

\subsection{Transfer to ABotN-Bench}\label{sec:external}

\independent{\textbf{Zero-shot transfer from live streets to 3D reconstructions.}}
To test whether symbolic conduct rules generalize beyond CityNav's simulator, we deploy the exact same 34-skill library without retraining on streets and buildings reconstructed via 3D Gaussian splatting in ABotN-Bench~\citep{ThreeDGS,ABotN1}.
A lightweight adapter fuses three RGB-D views with odometry into the online occupancy grid of Section~\ref{sec:state}, derives a depth range scan and clips unclear A* segments before the independent occupancy evaluator checks each trajectory step.

\independent{\textbf{Architectural comparison with navigation foundation models.}}
PointBench requires halting within half a meter of the target while permitting at most two collision steps outdoors and zero indoors.
Tab.~\ref{tab:point} contrasts CoCo against visual waypoint policies and two large-scale navigation foundation models, where ABot-N0 pairs a pretrained language backbone with a learned action expert~\citep{ABotN0} and ABot-N1 couples a slow visual reasoning model selecting pixel goals with a fast waypoint predictor~\citep{ABotN1}.
Without any task-specific embodied pretraining, CoCo reaches 89.8\% outdoor PointBench success, surpassing ABot-N0 by 12.9 percentage points and outperforming every prior visual policy while approaching ABot-N1's 92.9\%, and reaches 88.8\% indoors.

\begin{table}[!htbp]
\begin{minipage}[t]{.626\linewidth}
  \caption{PointBench transfer results (\%). S, M and L denote short, medium and long outdoor routes, Easy and Hard denote indoor tiers, and baseline scores follow the ABot-N1 benchmark~\citep{ABotN1}.}
  \label{tab:point}
  \tbl\renewcommand{\arraystretch}{1.19}\setlength{\tabcolsep}{1.93pt}
  \begin{tabular}{l*{9}{c}}
  \toprule
  \tablehead
  &\multicolumn{5}{c}{\textit{Outdoor}} & \multicolumn{4}{c}{\textit{Indoor}}\\
  \tablehead
  Method & S\up & M\up & L\up & SR\up & SPL\up & Easy\up & Hard\up & SR\up & SPL\up\\
  \midrule
  GNM~\citep{GNM} & 66.7 & 32.0 & 18.7 & 39.1 & 36.7 & 30.8 & 22.5 & 26.7 & 26.6 \\
ViNT~\citep{ViNT} & 92.0 & 50.7 & 44.0 & 62.2 & 62.2 & 32.5 & 23.3 & 27.9 & 27.9 \\
NoMaD~\citep{NoMaD} & 90.7 & 45.3 & 32.0 & 56.0 & 55.7 & 20.8 & 19.2 & 20.0 & 19.6 \\
CityWalker~\citep{CityWalker} & 73.3 & 40.0 & 33.3 & 48.9 & 48.3 & 23.3 & 20.0 & 21.7 & 21.6 \\
SocialNav~\citep{SocialNav} & 93.3 & 64.0 & 58.7 & 72.0 & 71.9 & 46.7 & 38.3 & 42.5 & 42.5 \\
\rowcolor{GoalBand!54!white} ABot-N0~\citep{ABotN0} & 93.3 & 72.0 & 65.3 & 76.9 & 76.9 & 91.7 & 87.5 & 89.6 & 85.6 \\
\rowcolor{GoalBand!54!white} ABot-N1~\citep{ABotN1} & 96.0 & 94.7 & 88.0 & 92.9 & 91.4 & 95.0 & 95.8 & 95.4 & 93.7 \\
\groupsep
\rowcolor{TblOurs} \ours{CoCo} & \ours{97.3} & \ours{90.7} & \ours{81.3} & \ours{89.8} & \ours{86.3} & \ours{90.0} & \ours{87.5} & \ours{88.8} & \ours{74.6} \\
 
  \bottomrule
  \end{tabular}
\end{minipage}\hfill
\begin{minipage}[t]{.350\linewidth}
  \caption{POIBench results (\%). CoCo uses entrance coordinates, whereas ABot-N1 uses storefront names.}
  \label{tab:poi}
  \tbl\renewcommand{\arraystretch}{1.49}\setlength{\tabcolsep}{2.84pt}
  \begin{tabular}{lcc}
  \toprule
  \tablehead
  Method & SR\up & SPL\up\\
  \midrule
  ViNT~\citep{ViNT} & 19.0 & 18.2 \\
OmniNav~\citep{OmniNav} & 23.9 & 22.4 \\
OmniNav + BridgeNav~\citep{BridgeNav} & 34.4 & 31.5 \\
\rowcolor{GoalBand!54!white} ABot-N0~\citep{ABotN0} & 20.9 & 17.7 \\
POINav~\citep{POINav} & 42.3 & 40.3 \\
\rowcolor{GoalBand!54!white} ABot-N1~\citep{ABotN1} & 77.3 & 72.6 \\
\groupsep
\rowcolor{TblOurs} \ours{CoCo} & \ours{96.3} & \ours{93.7} \\
 
  \bottomrule
  \end{tabular}
\end{minipage}
\end{table}

\begin{figure}[!htbp]
  \plot{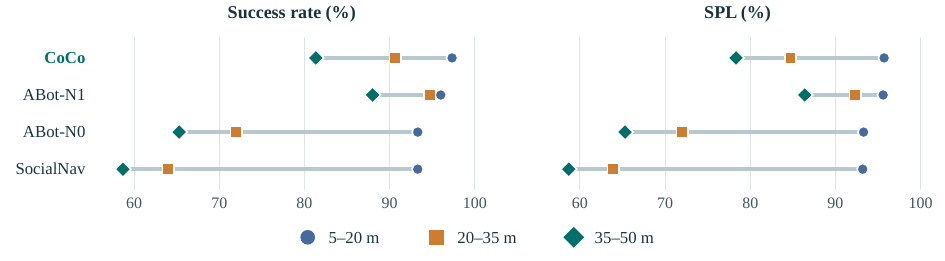}
  \caption{\textbf{CoCo leads all baselines on short outdoor paths while diverging gradually across longer multi-crossing horizons.} The three PointBench brackets span 5 to 20, 20 to 35 and 35 to 50 meters, where steeper downward slopes reflect greater accuracy loss as outdoor routes lengthen across intersections.}
  \label{fig:horizon}
\end{figure}

\independent{\textbf{Why explicit metric geometry leads at short horizons.}}
Breaking outdoor PointBench down by route length in Fig.~\ref{fig:horizon} exposes a clear architectural tradeoff across spatial horizons.
On short 5 to 20 meter routes, CoCo reaches 97.3\% success and outperforms every baseline including ABot-N1 at 96.0\%, because explicit metric occupancy and directed sidewalk-to-road penalties enforce curb boundaries more strictly than learned visual priors.
As journeys lengthen to 35 to 50 meters across multiple intersections, CoCo declines to 81.3\% behind ABot-N1's 88.0\%, revealing that high-level visual reasoning retains an advantage when recovering far-side sidewalks and new crosswalk entrances under substantial viewpoint shifts along unfamiliar urban blocks.

\begin{figure}[!htbp]
  \plot{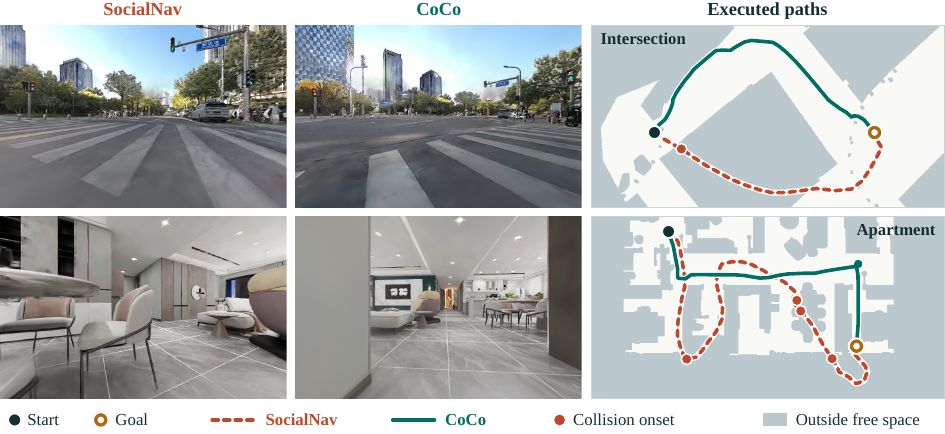}
  \caption{\textbf{Persistent semantic-metric mapping keeps CoCo inside traversable bounds where short-horizon visual policies clip edges.} Each row pairs camera views with executed trajectories for SocialNav and CoCo, marking collision onsets with red dots where only CoCo stays within budget.}
  \label{fig:pointpairs}
\end{figure}

\independent{\textbf{Persistent spatial memory versus short-window visual prediction.}}
Local replays of CoCo and SocialNav~\citep{SocialNav} in Fig.~\ref{fig:pointpairs} clarify how architectural state representations shape physical trajectories.
Because SocialNav infers waypoints solely from recent forward images, odometry and relative goal vectors, it lacks persistent memory of lateral boundaries once they exit the camera frustum.
At the outdoor intersection in the top row, both policies halt within a quarter meter of the goal, yet SocialNav cuts across visually flat pavement outside the traversable crosswalk and exhausts the collision budget before clearing the junction, whereas CoCo routes cleanly along the connected crossing recorded in its persistent online semantic-metric occupancy grid.

\Needspace{7\baselineskip}
\independent{\textbf{Clearance margins and final-meter precision.}}
In the indoor apartment in the bottom row of Fig.~\ref{fig:pointpairs}, SocialNav clips dining furniture while turning sharply toward the target, whereas CoCo traces the open aisle and maintains wider lateral clearance around obstacles.
This conservative safety buffer explains the indoor trade-off in Tab.~\ref{tab:point}, where CoCo matches ABot-N0 in success (88.8\% versus 89.6\%) while accepting longer paths and lower SPL (74.6\% versus 85.6\%).
On POIBench in Tab.~\ref{tab:poi}, where CoCo receives target storefront entrance coordinates, the same local map and skill library navigate off the sidewalk into the entrance zone with 96.3\% success and 93.7\% SPL, confirming strong geometric precision once the target location is grounded.
Moreover, forensic analysis in Appendix~\ref{apdx:scenes} shows that 19 of CoCo's 23 outdoor PointBench failures still finish inside the target radius, confirming that residual errors stem from semantic map-boundary mismatches along curbs rather than goal-finding collapse.

\subsection{Motion planning between model calls}\label{sec:interface}

\begin{figure}[!htbp]
  \plot{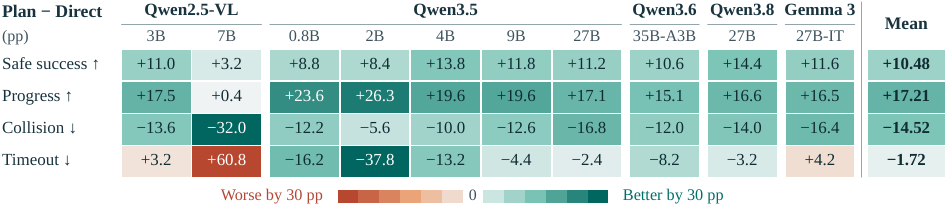}
  \caption{\textbf{Decoupling local arc replanning from model calls lifts every visual backbone across CityNav.} Each cell reports the percentage-point shift from Direct to Plan, with teal marking gains, orange marking regressions, shading saturated at 30 points and an equal-weight mean across all ten models.}
  \label{fig:interface}
\end{figure}

To isolate closed-loop geometric replanning versus control-rate skills, we compare Direct and Plan interfaces across all ten vision-language backbones on CityNav and plot every metric shift in Fig.~\ref{fig:interface}.

\independent{\textbf{Closed-loop replanning removes open-loop waypoint collisions.}}
Replacing Direct waypoint tracking with Plan arc replanning increases safe success for all ten visual backbones in Fig.~\ref{fig:interface}, multiplying mean safe success by 22$\times$ from 0.50\% to 10.98\% while cutting mean collisions by 14.52 percentage points.
This consistent cross-model jump confirms that continuous obstacle avoidance belongs inside a control-rate geometric planner re-scoring candidate arcs against every scan rather than inside an open-loop fixed waypoint tracker.

\independent{\textbf{Why online model cadence still creates a ceiling.}}
Even with Plan enabled, however, the local planner must honor high-level wait commands until the next language model response arrives.
Qwen2.5-VL-7B illustrates this ceiling acutely, lowering collisions by 32.0 points to 12.0\% while driving timeouts up by 60.8 points to 74.6\% because cautious stops persist long after pedestrians clear.
Bridging the remaining 2.10$\times$ gap from the strongest Plan agent (16.00\%) to CoCo (33.60\%) therefore requires moving conduct predicates themselves out of slow model queries and into control-rate executable code skills updated at full sensor frequency.

\subsection{Passing and recovery in CoCo}\label{sec:ablation}

\independent{\textbf{Rare boundary triggers govern most journeys.}}
Measuring skill activity across CityNav test episodes in Fig.~\ref{fig:reach} confirms the reach asymmetry predicted in Section~\ref{sec:reach}.
Predictive passing in Eq.~\ref{eq:passing} intervenes on fewer than four percent of control steps yet actively shapes more than four out of five journeys, with bottleneck yielding exhibiting the same high reach-to-frequency ratio, demonstrating that a handful of localized social decisions govern long stretches of otherwise routine sidewalk, corner and crossing navigation.

\begin{table}[!htbp]
\begin{minipage}[t]{.504\linewidth}
  \caption{Validation ablation of recovery and corner tracking without images. SPL is in percent, while Ped.\ and Lane count pedestrian contacts and illegal lane entries.}
  \label{tab:components}
  \tbl\renewcommand{\arraystretch}{1.22}\setlength{\tabcolsep}{6.15pt}
  \begin{tabular}{l*{5}{c}}
  \toprule
  \tablehead
  Track & Planner & Safe\up & SPL\up & Ped.\dn & Lane\dn\\
  \midrule
  \rowcolor{GoalBand!35!white} A & Recovery & 23/137 & 16.73 & 6 & 15 \\
\rowcolor{GoalBand!35!white}  & + Turn & 25/137 & 18.19 & 7 & 14 \\
\rowcolor{GoalBand!35!white}  & + Clearance & 25/137 & 18.19 & 5 & 14 \\
\groupsep
\rowcolor{TextBand!35!white} B & Corridor & 11/106 & 10.16 & 7 & 21 \\
\rowcolor{TextBand!35!white}  & + Corners & 21/106 & 19.71 & 4 & 6 \\
 
  \bottomrule
  \end{tabular}
\end{minipage}\hfill
\begin{minipage}[t]{.474\linewidth}
  \caption{Paired CityNav test outcomes against an earlier controller. Gain counts CoCo-only safe arrivals and Loss counts baseline-only wins.}
  \label{tab:transitions}
  \tbl\renewcommand{\arraystretch}{1.46}\setlength{\tabcolsep}{4.67pt}
  \begin{tabular}{l*{6}{c}}
  \toprule
  \tablehead
  Track & $n$ & Both\up & Neither\dn & Gain\up & Loss\dn & Net\up\\
  \midrule
  A & 235 & 32 & 139 & \cellcolor{PlanBand!52!white}50 & \cellcolor{DirectBand!52!white}14 & $+36$ \\
B & 179 & 29 & 108 & \cellcolor{PlanBand!52!white}30 & \cellcolor{DirectBand!52!white}12 & $+18$ \\
C & 86 & 15 & 54 & \cellcolor{PlanBand!52!white}12 & \cellcolor{DirectBand!52!white}5 & $+7$ \\
\rowcolor{PlanBand} All & 500 & 76 & 301 & 92 & 31 & $+61$ \\
 
  \bottomrule
  \end{tabular}
\end{minipage}
\end{table}

\independent{\textbf{Safe stall recovery and corner alignment.}}
Validating the recovery mechanisms of Section~\ref{sec:motion} without images in Tab.~\ref{tab:components} isolates two complementary gains.
On Track A, adding route-directed realignment turns lifts safe arrivals from 23 to 25 of 137 validation tasks, and gating those turns on nearby actor clearance preserves every gained arrival while cutting pedestrian contacts from 7 to 5.
On Track B, steering toward parsed corner waypoints rather than the coarse corridor center nearly doubles safe arrivals from 11 to 21 of 106 routes while slashing unauthorized motor-lane entries from 21 down to 6 across all held-out Track B validation streets.

\begin{figure}[!htbp]
  \plot{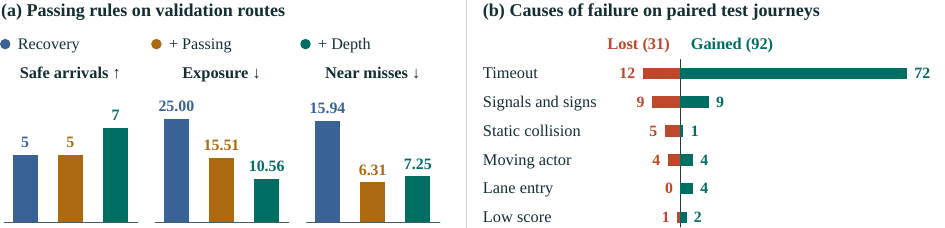}
  \caption{\textbf{Depth-verified ground support resolves lane intrusions, and CoCo's test gains come primarily from resolving stalls.} Panel (a) incrementally adds passing rules and depth support checks on validation streets, while panel (b) decomposes paired test gains and losses by the losing controller's failure mode.}
  \label{fig:paired}
\end{figure}

\Needspace{6\baselineskip}
\independent{\textbf{Ground verification resolves the crowd-versus-lane tradeoff.}}
Adding predictive passing and yielding alone on validation streets in panel (a) of Fig.~\ref{fig:paired} reduces time spent crowding pedestrians, yet unintentionally raises illegal lane entries because wide detours push the robot off the curb.
Enforcing the depth-projected footprint support gate $g_d$ of Section~\ref{sec:state} alongside moderated offset weights rules out unsupported wide shifts and lifts safe arrivals, showing how ground verification reconciles pedestrian comfort with lane compliance.

\independent{\textbf{Paired journey transitions across the test split.}}
Pairing CoCo against an earlier controller that already tracks crossings and executes basic stall recovery isolates the net impact of updated corner tracking, pedestrian memory and responsive resume logic in Tab.~\ref{tab:transitions}.
Across all 500 test journeys, CoCo achieves a net gain of 61 safe arrivals (92 gained versus 31 lost), with panel (b) of Fig.~\ref{fig:paired} tracing over three-quarters of those gains to routes where the earlier controller timed out or hit its step budget.
Every net improvement occurs in synthetic districts where social yielding governs progress, whereas safe arrivals dip on native streets dominated by rigid curb geometry.

\subsection{Revising a rule for occluded corners}\label{sec:rsi}

To move beyond multi-skill upgrades and dissect a single offline RSI edit under Algorithm~\ref{alg:revision}, we run Qwen3-14B as the proposer on identical CityNav development seeds from two libraries under the protocol in Appendix~\ref{apdx:protocol}.

\independent{\textbf{Library saturation and targeted exception discovery.}}
Starting from the complete 32-skill reference library, the proposer synthesizes a new approaching-actor rule that preserves all selection arrivals yet increases personal-space crowding, and subsequent courtesy edits leave trajectories unchanged, leading the acceptance gate of Eq.~\ref{eq:gate} to reject every candidate.
When we repeat the identical search on a reduced 25-skill library without the seven pedestrian and cyclist skills, however, the gate accepts a targeted revision to the occluded-corner rule.
Whereas the original rule throttles speed whenever a static edge occludes the sidewalk ahead, the revised function fires only when a tracked actor lies on a potential collision course and scales its speed cap inversely with imminent time to collision, allowing normal travel past empty corners without sacrificing nearby collision avoidance.

\independent{\textbf{Trigger scope outweighs continuous parameter tuning.}}
Factoring the accepted edit by restoring the original predicate and the original speed formula independently uncovers a striking structural insight.
Narrowing the activation predicate alone captures virtually the entire validation objective gain, lifting the score from 68.903 to 83.253 out of 83.254, whereas the new speed formula contributes just 0.001 additional points once empty corners are excluded.
Because downstream skills in Eq.~\ref{eq:bus} still cap speed for physical obstacles ahead, revising \emph{when} a rule intervenes proves far more consequential than fine-tuning its continuous numeric output.

\independent{\textbf{Why early collisions can distort social metrics.}}
Although the accepted revision lowers mean personal-space exposure across both the selection and reserve splits, tracing individual reserve runs exposes an important evaluation pitfall.
On one school route, an early bicycle collision terminates the revised episode before the baseline robot finishes even five percent of its journey, artificially reducing accumulated exposure by cutting the interaction short.
Sound offline RSI gating must therefore evaluate social exposure jointly with survival progress and intervention timing rather than treating scalar exposure averages in isolation during candidate selection.

\subsection{From a changed command to a changed outcome}\label{sec:effect}

To test Proposition~\ref{prop:scope} and Eq.~\ref{eq:split} empirically on unseen streets, we replay both reduced libraries differing solely in the occluded-corner skill across the remaining 157 synthetic validation social routes, recording the first trigger opportunity, first actuator command divergence and final journey outcome for every pair.

\begin{figure}[!htbp]
  \plot{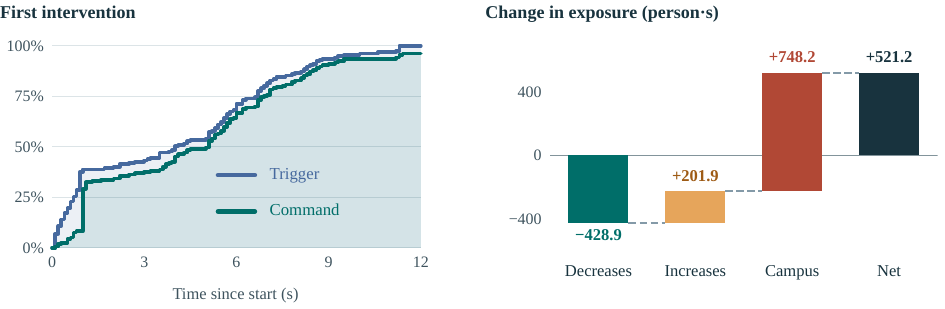}
  \caption{\textbf{A single occluded-corner edit diverges commands on nearly every route while one prolonged stall reverses mean exposure.} Cumulative trigger and command-divergence curves track all 157 paired validation replays, while the exposure distribution separates the outlier campus stall from all other routes.}
  \label{fig:revision}
\end{figure}

\independent{\textbf{Downstream rule masking delays or absorbs local edits.}}
Although the original occlusion predicate holds on all 157 journeys and immediately alters the speed cap on the parameter bus, Fig.~\ref{fig:revision} shows that executed robot commands change immediately on only 85 routes, diverge later on 70 and stay completely identical on two.
This nearly fifty-percent masking rate directly reflects monotone skill composition in Eq.~\ref{eq:bus}, because whenever another active skill enforces a tighter pedestrian speed limit, relaxing the corner cap leaves executed commands unchanged.

\independent{\textbf{Net success conceals broad bidirectional churn.}}
Across the 155 journeys whose executed commands diverge, the single edit gains nine safe arrivals while losing eight, yielding a net gain of just one arrival while overturning nearly one third of the 25 routes originally solved.
Exact factorization in Eq.~\ref{eq:split} makes this behavior transparent by showing that a tiny aggregate delta can arise from near-unit reach multiplied by opposing post-divergence outcomes rather than from localized indifference to the modified occluded-corner rule.

\Needspace{8\baselineskip}
\independent{\textbf{A single prolonged stall can invert the exposure mean.}}
While median personal-space exposure change across the 157 pairs equals zero and the remaining 156 routes collectively cut exposure by 227 person seconds, mean exposure rises sharply due to a single campus journey where both libraries fail.
As isolated in Fig.~\ref{fig:revision}, the edited policy stalls stationary beside pedestrians for most of that episode, adding 748.20 person seconds and outweighing every improvement elsewhere.
An experience archive logging only binary arrival outcomes would stay blind to this reversal, showing why paired reach and exposure diagnostics matter for self-improvement.

\section{Discussion}\label{sec:limitations}

\independent{\textbf{Two distinct reasons to reject the same opening.}}
A narrow sidewalk gap can become inadmissible for two physically different reasons that call for opposite recovery strategies.
When a moving pedestrian steps into the corridor, waiting calmly resolves the conflict as soon as the walker passes, whereas at an irregular curb drop the exact same opening disappears because the ground beneath one flank falls away and persists even on an empty street.
This structural asymmetry explains why resolving prolonged social stalls still leaves substantial static-contact errors on native CARLA maps in Tab.~\ref{tab:strata}, because moving safely again requires affirmative depth evidence of supporting ground beneath the next footstep rather than mere passive patience.

\independent{\textbf{Counterfactual pairs for curating rule revisions.}}
Failure logs centered exclusively on collisions document cases where a policy braked too late, yet yielding until a feasible journey expires is an equally costly error in interactive traffic.
Constructing balanced revision evidence for a stop or yield predicate therefore benefits from pairing an approach that genuinely requires braking with a geometrically similar scene that requires releasing the brake.
Because two such encounters can share nearly identical static layouts while differing solely in a pedestrian's heading or velocity, contrastive pairs supply sharper diagnostic signal to an offline agent than raw failures.

\independent{\textbf{Accelerating paired evaluation through edit reach.}}
Proposition~\ref{prop:scope} yields a direct computational shortcut for scaling offline recursive self-improvement across larger benchmark suites.
Any validation journey on which the trigger predicate $G$ never activates produces guaranteed identical trajectories and can be skipped without re-simulation, while a checkpointed simulator can further reuse each incumbent rollout up to its first opportunity for disagreement $T_G$.
Crucially, the occluded-corner experiment in Section~\ref{sec:effect} proves that this reach index must union both the old and new triggers, since indexing only the narrowed predicate would overlook every empty corner where the previous rule unnecessarily slowed the approaching robot on empty sidewalks.

\independent{\textbf{From simulated personal space to real sidewalk conduct.}}
CityNav quantifies pedestrian comfort by integrating time spent inside asymmetric personal-space envelopes, yet human judgments on shared sidewalks depend strongly on intent and relative motion.
Two encounters of identical duration feel markedly different to a pedestrian standing patiently in a queue versus someone being trailed closely from behind.
Extending our framework to physical field deployments could hold separation distance fixed while testing how approach angle, gaze cues and passing velocity shape perceived social courtesy on real shared city sidewalks and crosswalks.

\section{Conclusion}\label{sec:conclusion}

Just as human social life leaves most continuous movements permissible while prohibiting a discrete set of unsafe or discourteous actions, embodied urban navigation need not entrust every decision to an opaque neural brain or slow online language queries.
Code of Conduct (CoCo) turns this principle into an auditable Code-Only-as-Policy architecture that deploys discrete, priority-ordered functions to guard gap timing, ground support and traffic rules while a control-rate planner selects smooth trajectories inside admissible space without online language calls.
Through this division of labor, a single offline-revised library more than doubles the safe success rate of the strongest online vision language agent on interactive CityNav streets at a fraction of its per-step compute, outperforms learned goal policies by over three times under sparse goals and transfers zero-shot to reconstructed real-world urban streets, crosswalks and indoor environments across ABotN-Bench.

In the era of large language models, representing navigation conduct as executable functions revised through recursive self-improvement is not a return to brittle hand-crafted rules, but a path toward systematically covering both common norms and rare corner cases.
Our paired-replay reach analysis shows that narrowing a single occluded-corner skill alters commands across 155 of 157 validation journeys while nearly canceling gains and losses in safe arrivals, revealing how local code edits propagate well beyond the corner where they first trigger.
Combining discrete executable policies with LLM-driven RSI and counterfactual reach archives therefore establishes Code-Only-as-Policy as a more general, interpretable and safer paradigm for embodied urban navigation.

\label{main-text-end}
\clearpage
\bibliographystyle{vitalplainnat}
\bibliography{references}

@article{CodeAsPolicies,
  author = {Liang, Jacky and Huang, Wenlong and Xia, Fei and Xu, Peng and Hausman, Karol and Ichter, Brian and Florence, Pete and Zeng, Andy},
  title = {{Code as Policies: Language Model Programs for Embodied Control}},
  journal = {arXiv preprint arXiv:2209.07753},
  year = {2022}
}

@article{ProgPrompt,
  author = {Singh, Ishika and Blukis, Valts and Mousavian, Arsalan and Goyal, Ankit and Xu, Danfei and Tremblay, Jonathan and Fox, Dieter and Thomason, Jesse and Garg, Animesh},
  title = {{ProgPrompt: Generating Situated Robot Task Plans using Large Language Models}},
  journal = {arXiv preprint arXiv:2209.11302},
  year = {2022}
}

@article{RoboScript,
  author = {Chen, Junting and Mu, Yao and Yu, Qiaojun and Wei, Tianming and Wu, Silang and Yuan, Zhecheng and Liang, Zhixuan and Yang, Chao and Zhang, Kaipeng and Shao, Wenqi and others},
  title = {{RoboScript: Code Generation for Free-Form Manipulation Tasks across Real and Simulation}},
  journal = {arXiv preprint arXiv:2402.14623},
  year = {2024}
}

@article{CodeBotler,
  author = {Hu, Zichao and Lucchetti, Francesca and Schlesinger, Claire and Saxena, Yash and Freeman, Anders and Modak, Sadanand and Guha, Arjun and Biswas, Joydeep},
  title = {{Deploying and Evaluating LLMs to Program Service Mobile Robots}},
  journal = {arXiv preprint arXiv:2311.11183},
  year = {2023}
}

@article{VoxPoser,
  author = {Huang, Wenlong and Wang, Chen and Zhang, Ruohan and Li, Yunzhu and Wu, Jiajun and Fei-Fei, Li},
  title = {{VoxPoser: Composable 3D Value Maps for Robotic Manipulation with Language Models}},
  journal = {arXiv preprint arXiv:2307.05973},
  year = {2023}
}

@article{ReKep,
  author = {Huang, Wenlong and Wang, Chen and Li, Yunzhu and Zhang, Ruohan and Fei-Fei, Li},
  title = {{ReKep: Spatio-Temporal Reasoning of Relational Keypoint Constraints for Robotic Manipulation}},
  journal = {arXiv preprint arXiv:2409.01652},
  year = {2024}
}

@article{Voyager,
  author = {Wang, Guanzhi and Xie, Yuqi and Jiang, Yunfan and Mandlekar, Ajay and Xiao, Chaowei and Zhu, Yuke and Fan, Linxi and Anandkumar, Anima},
  title = {{Voyager: An Open-Ended Embodied Agent with Large Language Models}},
  journal = {arXiv preprint arXiv:2305.16291},
  year = {2023}
}

@article{Eureka,
  author = {Ma, Yecheng Jason and Liang, William and Wang, Guanzhi and Huang, De-An and Bastani, Osbert and Jayaraman, Dinesh and Zhu, Yuke and Fan, Linxi and Anandkumar, Anima},
  title = {{Eureka: Human-Level Reward Design via Coding Large Language Models}},
  journal = {arXiv preprint arXiv:2310.12931},
  year = {2023}
}

@article{GenSim,
  author = {Wang, Lirui and Ling, Yiyang and Yuan, Zhecheng and Shridhar, Mohit and Bao, Chen and Qin, Yuzhe and Wang, Bailin and Xu, Huazhe and Wang, Xiaolong},
  title = {{GenSim: Generating Robotic Simulation Tasks via Large Language Models}},
  journal = {arXiv preprint arXiv:2310.01361},
  year = {2023}
}

@article{ModuLoop,
  author = {Yoon, Gina and Lee, Sumin and Sim, Joo Yong},
  title = {{ModuLoop : Low-Level Code Generation using Modular Synthesizer and Closed-Loop Debugger for Robotic Control}},
  journal = {arXiv preprint arXiv:2606.03047},
  year = {2026}
}

@article{AOR,
  author = {Kumar, Vaishak},
  title = {{Act-Observe-Rewrite: Multimodal Coding Agents as In-Context Policy Learners for Robot Manipulation}},
  journal = {arXiv preprint arXiv:2603.04466},
  year = {2026}
}

@article{ACE,
  author = {CaP Team and Wei, Changxu and Qing, Yunpeng and Ma, Guozheng and Liu, Bowen and He, Zexin and Kong, Yilun and Gu, Haoming and Liu, Jingyuan and Zhu, Tianyu and others},
  title = {{ACE-CaP-0: Real-World Code-as-Policies in the Era of Experience}},
  journal = {arXiv preprint arXiv:2611.16872},
  year = {2026}
}

@article{CodeActionBench,
  author = {Lyu, Yiheng and Jiang, Xueying and Li, Wenhao and Lu, Shijian and Zhang, Gongjie},
  title = {{CodeActionBench: Evaluating Agentic Code-as-Policy for Embodied Manipulation}},
  journal = {arXiv preprint arXiv:2609.33807},
  year = {2026}
}

@article{GNM,
  author = {Shah, Dhruv and Sridhar, Ajay and Bhorkar, Arjun and Hirose, Noriaki and Levine, Sergey},
  title = {{GNM: A General Navigation Model to Drive Any Robot}},
  journal = {arXiv preprint arXiv:2210.03370},
  year = {2022}
}

@article{ViNT,
  author = {Shah, Dhruv and Sridhar, Ajay and Dashora, Nitish and Stachowicz, Kyle and Black, Kevin and Hirose, Noriaki and Levine, Sergey},
  title = {{ViNT: A Foundation Model for Visual Navigation}},
  journal = {arXiv preprint arXiv:2306.14846},
  year = {2023}
}

@article{NoMaD,
  author = {Sridhar, Ajay and Shah, Dhruv and Glossop, Catherine and Levine, Sergey},
  title = {{NoMaD: Goal Masked Diffusion Policies for Navigation and Exploration}},
  journal = {arXiv preprint arXiv:2310.07896},
  year = {2023}
}

@article{CityWalker,
  author = {Liu, Xinhao and Li, Jintong and Jiang, Yicheng and Sujay, Niranjan and Yang, Zhicheng and Zhang, Juexiao and Abanes, John and Zhang, Jing and Feng, Chen},
  title = {{CityWalker: Learning Embodied Urban Navigation from Web-Scale Videos}},
  journal = {arXiv preprint arXiv:2411.17820},
  year = {2024}
}

@article{MBRA,
  author = {Hirose, Noriaki and Ignatova, Lydia and Stachowicz, Kyle and Glossop, Catherine and Levine, Sergey and Shah, Dhruv},
  title = {{Learning to Drive Anywhere with Model-Based Reannotation}},
  journal = {arXiv preprint arXiv:2505.05592},
  year = {2025}
}

@article{S2E,
  author = {He, Honglin and Ma, Yukai and Squicciarini, Brad and Wu, Wayne and Zhou, Bolei},
  title = {{From Seeing to Experiencing: Scaling Navigation Foundation Models with Reinforcement Learning}},
  journal = {arXiv preprint arXiv:2507.22028},
  year = {2025}
}

@article{FlowPilot,
  author = {He, Honglin and Liu, Zhizheng and Ma, Yukai and Zhou, Bolei},
  title = {{From Imitation to Alignment: Human-Preference Flow Policies for Long-Horizon Sidewalk Navigation}},
  journal = {arXiv preprint arXiv:2606.12603},
  year = {2026}
}

@article{NavDP,
  author = {Cai, Wenzhe and Peng, Jiaqi and Yang, Yuqiang and Zhang, Yujian and Wei, Meng and Wang, Hanqing and Chen, Yilun and Wang, Tai and Pang, Jiangmiao},
  title = {{NavDP: Learning Sim-to-Real Navigation Diffusion Policy with Privileged Information Guidance}},
  journal = {arXiv preprint arXiv:2505.08712},
  year = {2025}
}

@article{XNavDP,
  author = {Yang, Tianyu and Zeng, Yiming and Cai, Wenzhe and Yang, Yuqiang and Peng, Jiaqi and Cheng, Hui and Pang, Jiangmiao and Wang, Tai},
  title = {{X-NavDP: Generalizing Navigation Diffusion Policy to Novel Behavior and Embodiments with Group Q-score Reweighted Matching}},
  journal = {arXiv preprint arXiv:2607.28560},
  year = {2026}
}

@article{SocialNav,
  author = {Chen, Ziyi and Guo, Yingnan and Chu, Zedong and Luo, Minghua and Shen, Yanfen and Sun, Mingchao and Hu, Junjun and Xie, Shichao and Yang, Kuan and Shi, Pei and others},
  title = {{SocialNav: Training Human-Inspired Foundation Model for Socially-Aware Embodied Navigation}},
  journal = {arXiv preprint arXiv:2511.21135},
  year = {2025}
}

@article{NaVILA,
  author = {Cheng, An-Chieh and Ji, Yandong and Yang, Zhaojing and Gongye, Zaitian and Zou, Xueyan and Kautz, Jan and B{\i}y{\i}k, Erdem and Yin, Hongxu and Liu, Sifei and Wang, Xiaolong},
  title = {{NaVILA: Legged Robot Vision-Language-Action Model for Navigation}},
  journal = {arXiv preprint arXiv:2412.04453},
  year = {2024}
}

@article{StreamVLN,
  author = {Wei, Meng and Wan, Chenyang and Yu, Xiqian and Wang, Tai and Yang, Yuqiang and Mao, Xiaohan and Zhu, Chenming and Cai, Wenzhe and Wang, Hanqing and Chen, Yilun and others},
  title = {{StreamVLN: Streaming Vision-and-Language Navigation via SlowFast Context Modeling}},
  journal = {arXiv preprint arXiv:2507.05240},
  year = {2025}
}

@article{NavGPT3,
  author = {Zhou, Gengze and Hong, Yicong and Zhang, Jiazhao and Zhao, Xunyi and Zhou, Jian and Lei, Zixing and Wang, Zun and Zhao, Chongyang and Chen, Xionghui and Gould, Stephen and others},
  title = {{NavGPT-3: Harnessing Context in a Hierarchical Navigation Runtime}},
  journal = {arXiv preprint arXiv:2610.10787},
  year = {2026}
}

@article{SayCan,
  author = {Ahn, Michael and Brohan, Anthony and Brown, Noah and Chebotar, Yevgen and Cortes, Omar and David, Byron and Finn, Chelsea and Fu, Chuyuan and Gopalakrishnan, Keerthana and Hausman, Karol and others},
  title = {{Do As I Can, Not As I Say: Grounding Language in Robotic Affordances}},
  journal = {arXiv preprint arXiv:2204.01691},
  year = {2022}
}

@article{LMNav,
  author = {Shah, Dhruv and Osinski, Blazej and Ichter, Brian and Levine, Sergey},
  title = {{LM-Nav: Robotic Navigation with Large Pre-Trained Models of Language, Vision, and Action}},
  journal = {arXiv preprint arXiv:2207.04429},
  year = {2022}
}

@article{NavGPT,
  author = {Zhou, Gengze and Hong, Yicong and Wu, Qi},
  title = {{NavGPT: Explicit Reasoning in Vision-and-Language Navigation with Large Language Models}},
  journal = {arXiv preprint arXiv:2305.16986},
  year = {2023}
}

@article{VLMaps,
  author = {Huang, Chenguang and Mees, Oier and Zeng, Andy and Burgard, Wolfram},
  title = {{Visual Language Maps for Robot Navigation}},
  journal = {arXiv preprint arXiv:2210.05714},
  year = {2022}
}

@article{OpenVLA,
  author = {Kim, Moo Jin and Pertsch, Karl and Karamcheti, Siddharth and Xiao, Ted and Balakrishna, Ashwin and Nair, Suraj and Rafailov, Rafael and Foster, Ethan and Lam, Grace and Sanketi, Pannag and others},
  title = {{OpenVLA: An Open-Source Vision-Language-Action Model}},
  journal = {arXiv preprint arXiv:2406.09246},
  year = {2024}
}

@article{DiffusionPolicy,
  author = {Chi, Cheng and Xu, Zhenjia and Feng, Siyuan and Cousineau, Eric and Du, Yilun and Burchfiel, Benjamin and Tedrake, Russ and Song, Shuran},
  title = {{Diffusion Policy: Visuomotor Policy Learning via Action Diffusion}},
  journal = {arXiv preprint arXiv:2303.04137},
  year = {2023}
}

@article{ABotN0,
  author = {Chu, Zedong and Xie, Shichao and Wu, Xiaolong and Shen, Yanfen and Luo, Minghua and Wang, Zhengbo and Liu, Fei and Leng, Xiaoxu and Hu, Junjun and Yin, Mingyang and others},
  title = {{ABot-N0: Technical Report on the VLA Foundation Model for Versatile Embodied Navigation}},
  journal = {arXiv preprint arXiv:2602.11598},
  year = {2026}
}

@article{ABotN1,
  author = {Gong, Ruiyan and Guo, Yingnan and Hu, Junjun and Kong, Jintao and Leng, Xiaoxu and Li, Tianlun and Li, Weize and Liu, Fei and Liu, Zhicheng and Lu, Jia and others},
  title = {{ABot-N1: Toward a General Visual Language Navigation Foundation Model}},
  journal = {arXiv preprint arXiv:2607.10383},
  year = {2026}
}

@article{SCAND,
  author = {Karnan, Haresh and Nair, Anirudh and Xiao, Xuesu and Warnell, Garrett and Pirk, Soeren and Toshev, Alexander and Hart, Justin and Biswas, Joydeep and Stone, Peter},
  title = {{Socially Compliant Navigation Dataset (SCAND): A Large-Scale Dataset of Demonstrations for Social Navigation}},
  journal = {arXiv preprint arXiv:2203.15041},
  year = {2022}
}

@article{UrbanNav,
  author = {Marpally, Shashank Rao and Wang, Allan and Ghotavadekar, Atharva and Ribeiro, Renato Alexandre and Le, Nhat and Bachiller-Burgos, Pilar and Goyal, Pranav and Agrawal, Subham and Nitta, Yasuhiro and Han, Howard Ziyu and others},
  title = {{ACME: A Multi-Cultural, Multi-Embodiment Social-Navigation Dataset}},
  journal = {arXiv preprint arXiv:2607.21964},
  year = {2026}
}

@article{StreetLearn,
  author = {Mirowski, Piotr and Banki-Horvath, Andras and Anderson, Keith and Teplyashin, Denis and Hermann, Karl Moritz and Malinowski, Mateusz and Grimes, Matthew Koichi and Simonyan, Karen and Kavukcuoglu, Koray and Zisserman, Andrew and others},
  title = {{The StreetLearn Environment and Dataset}},
  journal = {arXiv preprint arXiv:1903.01292},
  year = {2019}
}

@article{CARLA,
  author = {Dosovitskiy, Alexey and Ros, German and Codevilla, Felipe and Lopez, Antonio and Koltun, Vladlen},
  title = {{CARLA: An Open Urban Driving Simulator}},
  journal = {arXiv preprint arXiv:1711.03938},
  year = {2017}
}

@article{Habitat3,
  author = {Puig, Xavier and Undersander, Eric and Szot, Andrew and Cote, Mikael Dallaire and Yang, Tsung-Yen and Partsey, Ruslan and Desai, Ruta and Clegg, Alexander William and Hlavac, Michal and Min, So Yeon and others},
  title = {{Habitat 3.0: A Co-Habitat for Humans, Avatars and Robots}},
  journal = {arXiv preprint arXiv:2310.13724},
  year = {2023}
}

@article{SidewalkBench,
  author = {Liu, Zhizheng and He, Honglin and Alumootil, Vivek and Pandya, Akshat and Squicciarini, Brad and Wu, Wayne and Zhou, Bolei},
  title = {{SidewalkBench: Benchmarking Visual Navigation on Urban Sidewalks}},
  journal = {arXiv preprint arXiv:2606.16953},
  year = {2026}
}

@article{NavVerse,
  author = {Wu, Junzhe and Hu, Yue and Han, Zeyu and Chang, Po-Hsun and Dong, Yinan and Rabiei, Behrad and Ghaffari, Maani},
  title = {{NavVerse: Benchmarking Indoor-to-Outdoor Embodied Navigation in Continuous Robot Simulation}},
  journal = {arXiv preprint arXiv:2607.19695},
  year = {2026}
}

@article{ThreeDGS,
  author = {Kerbl, Bernhard and Kopanas, Georgios and Leimk\"uhler, Thomas and Drettakis, George},
  title = {{3D Gaussian Splatting for Real-Time Radiance Field Rendering}},
  journal = {arXiv preprint arXiv:2308.04079},
  year = {2023}
}

@article{Mask2Former,
  author = {Cheng, Bowen and Misra, Ishan and Schwing, Alexander G. and Kirillov, Alexander and Girdhar, Rohit},
  title = {{Masked-attention Mask Transformer for Universal Image Segmentation}},
  journal = {arXiv preprint arXiv:2112.01527},
  year = {2021}
}

@article{GroundingDINO,
  author = {Liu, Shilong and Zeng, Zhaoyang and Ren, Tianhe and Li, Feng and Zhang, Hao and Yang, Jie and Jiang, Qing and Li, Chunyuan and Yang, Jianwei and Su, Hang and others},
  title = {{Grounding DINO: Marrying DINO with Grounded Pre-Training for Open-Set Object Detection}},
  journal = {arXiv preprint arXiv:2303.05499},
  year = {2023}
}

@article{SPL,
  author = {Anderson, Peter and Chang, Angel and Chaplot, Devendra Singh and Dosovitskiy, Alexey and Gupta, Saurabh and Koltun, Vladlen and Kosecka, Jana and Malik, Jitendra and Mottaghi, Roozbeh and Savva, Manolis and others},
  title = {{On Evaluation of Embodied Navigation Agents}},
  journal = {arXiv preprint arXiv:1807.06757},
  year = {2018}
}

@article{DWA,
  author  = {Dieter Fox and Wolfram Burgard and Sebastian Thrun},
  title   = {The Dynamic Window Approach to Collision Avoidance},
  journal = {IEEE Robotics \& Automation Magazine},
  volume  = {4},
  number  = {1},
  pages   = {23--33},
  year    = {1997}
}

@incollection{ORCA,
  author    = {Jur van den Berg and Stephen J. Guy and Ming Lin and Dinesh Manocha},
  title     = {Reciprocal $n$-Body Collision Avoidance},
  booktitle = {Robotics Research (ISRR)},
  pages     = {3--19},
  publisher = {Springer},
  year      = {2011}
}

@inproceedings{MPPI,
  author    = {Grady Williams and Paul Drews and Brian Goldfain and James M. Rehg and Evangelos A. Theodorou},
  title     = {Aggressive Driving with Model Predictive Path Integral Control},
  booktitle = {ICRA},
  year      = {2016}
}

@inproceedings{MapillaryVistas,
  author    = {Gerhard Neuhold and Tobias Ollmann and Samuel Rota Bul{\`o} and Peter Kontschieder},
  title     = {The {Mapillary Vistas} Dataset for Semantic Understanding of Street Scenes},
  booktitle = {ICCV},
  year      = {2017}
}

@article{AStar,
  author = {Peter E. Hart and Nils J. Nilsson and Bertram Raphael},
  title = {A Formal Basis for the Heuristic Determination of Minimum Cost Paths},
  journal = {IEEE Transactions on Systems Science and Cybernetics},
  volume = {4}, number = {2}, pages = {100--107}, year = {1968}
}

@article{Shielding,
  author = {Alshiekh, Mohammed and Bloem, Roderick and Ehlers, Ruediger and K{\"o}nighofer, Bettina and Niekum, Scott and Topcu, Ufuk},
  title = {{Safe Reinforcement Learning via Shielding}},
  journal = {arXiv preprint arXiv:1708.08611},
  year = {2017}
}

@article{COAP,
  author = {Hu, Kairui and Hu, Siyuan and Hong, Fangzhou and Chen, Zhaoxi and Liu, Ziwei},
  title = {{Embodied Turing Machines: Stateful Code for Robot Recursive Self-Improvement}},
  journal = {arXiv preprint arXiv:2610.12369},
  year = {2026}
}

@article{STOP,
  author = {Zelikman, Eric and Lorch, Eliana and Mackey, Lester and Kalai, Adam Tauman},
  title = {{Self-Taught Optimizer (STOP): Recursively Self-Improving Code Generation}},
  journal = {arXiv preprint arXiv:2310.02304},
  year = {2023}
}

@article{DGM,
  author = {Zhang, Jenny and Hu, Shengran and Lu, Cong and Lange, Robert and Clune, Jeff},
  title = {{Darwin G{\"o}del Machine: Open-Ended Evolution of Self-Improving Agents}},
  journal = {arXiv preprint arXiv:2505.22954},
  year = {2025}
}

@inproceedings{RewardMachines,
  title={Using Reward Machines for High-Level Task Specification and Decomposition in Reinforcement Learning},
  author={Icarte, Rodrigo Toro and Klassen, Toryn and Valenzano, Richard and McIlraith, Sheila},
  booktitle={Proceedings of the 35th International Conference on Machine Learning},
  volume={80}, pages={2107--2116}, year={2018}, publisher={PMLR},
  url={https://proceedings.mlr.press/v80/icarte18a.html}
}

@inproceedings{DAgger,
  title={A Reduction of Imitation Learning and Structured Prediction to No-Regret Online Learning},
  author={Ross, Stephane and Gordon, Geoffrey and Bagnell, Drew},
  booktitle={Proceedings of the Fourteenth International Conference on Artificial Intelligence and Statistics},
  volume={15}, pages={627--635}, year={2011}, publisher={PMLR},
  url={https://proceedings.mlr.press/v15/ross11a.html}
}

@article{OmniNav,
  author = {Xue, Xinda and Hu, Junjun and Luo, Minghua and Xie, Shichao and Chen, Jintao and Xie, Zixun and Quan, Kuichen and Guo, Wei and Xu, Mu and Chu, Zedong},
  title = {{OmniNav: A Unified Framework for Prospective Exploration and Visual-Language Navigation}},
  journal = {arXiv preprint arXiv:2509.25687},
  year = {2025}
}

@article{BridgeNav,
  author = {Zhao, Yuxiang and Yang, Yirong and Zhu, Yanqing and Shen, Yanfen and Wang, Chiyu and Gu, Zhining and Shi, Pei and Guo, Wei and Xu, Mu},
  title = {{Bridging the Indoor-Outdoor Gap: Vision-Centric Instruction-Guided Embodied Navigation for the Last Meters}},
  journal = {arXiv preprint arXiv:2602.06427},
  year = {2026}
}

@article{POINav,
  author = {Gong, Ruiyan and Zhang, Meisheng and Zhao, Yuxiang and Sun, Mingchao and Shen, Yanfen and Chu, Zedong and Gu, Zhining and Guo, Wei and Cheng, Xiaolong and Li, Qiming and Niu, Kangning and Zhu, Yanqing and Wu, Xiaolong and Li, Tianlun and Xu, Mu},
  title = {{POINav: Benchmarking and Enhancing Final-Meters Arrival in Real-World Vision-Language Navigation}},
  journal = {arXiv preprint arXiv:2605.28237},
  year = {2026}
}
\clearpage
\appendix
\vitalappendixfloats
\section{The code skills in execution order}\label{apdx:skills}

Tab.~\ref{tab:skills} lists all 34 functions in execution order. Both adapters share this library.
Each function reads the current state and the parameters left by its predecessors. The record has 15 numeric fields, four flags and three strings for the active skill, mode and reason.
A crossing can require a stop while retaining an earlier speed limit.

\begin{table}[!ht]
  \caption{CoCo skills in execution order. Each box shows a principal branch. A failed requirement or an empty actor query skips that branch. The operation {\fontfamily{txtt}\selectfont cap(x)} replaces the speed limit $v$ by $\min(v,x)$.}
  \label{tab:skills}
  \tbl\setlength{\tabcolsep}{3pt}
  \begin{tabular}{lcc}
  \toprule
  \tablehead Order & Function and purpose & Pseudocode\\
  \midrule
  \noalign{\vskip 2pt}
  \skillentry{10}{RouteGuidedCruiseSkill}{Set the initial speed limit}{%
    v $\gets$ 1.22\\
    \skword{if} final \skword{and} goal $<$ 3.4: \skop{cap}(\skop{max}(0.36, 0.44 $\times$ goal))\\
    \skword{if} front $<$ 4.2: \skop{cap}(0.38 + 0.22 $\times$ front)}
  \skillentry{15}{UrbanSpeedComplianceSkill}{Adapt speed to pedestrian density}{%
    n $\gets$ countWalkersAndBikes(radius = 9.5)\\
    \skword{if} n $\geq$ 4: \skop{cap}(0.88)\\
    \skword{else} \skword{if} n $\geq$ 2 \skword{or} narrow: \skop{cap}(0.94)}
  \skillentry{18}{NaturalLegalExplorationSkill}{Explore open corridors}{%
    \skword{require} wide \skword{and} clear \skword{and} \skword{not} nearGoal\\
    t $\gets$ 0.08 \skword{if} roadAdjacent \skword{else} 0.14\\
    temperature $\gets$ \skop{max}(temperature, t)}
  \skillentry{20}{CoarseCorridorSidewalkSkill}{Follow the building frontage}{%
    \skword{require} wide \skword{and} drifting \skword{and} onStraightSidewalk\\
    bias $\gets$ correctOffset(wallDistance $-$ 2.15)\\
    \skop{cap}(0.90)}
  \skillentry{22}{VisualRoadEdgeSidewalkSkill}{Shift away from visible asphalt}{%
    \skword{require} wide \skword{and} asphaltSeen \skword{and} awayFromCrossingAndGoal\\
    side $\gets$ opposite(asphaltSide)\\
    \skword{if} clearance(side) $\geq$ 1.15: shift(side, 0.72)}
  \skillentry{24}{RoadwayVehicleBarrierSkill}{Slow near vehicle lanes}{%
    \skword{require} \skword{not} crossing \skword{and} laneAhead $\leq$ 5.2\\
    \skop{cap}(\skop{clip}(0.38 + 0.08 $\times$ laneAhead, 0.38, 0.68))\\
    radius $\gets$ \skop{max}(radius, 1.55)}
  \skillentry{25}{OnlineSemanticAStarSkill}{Track the next map subgoal}{%
    \skword{require} AStarActive\\
    \skop{cap}(speedLimit(indoor, clearance, \skop{abs}(turn)))\\
    bias $\gets$ 0}
  \skillentry{26}{SidewalkBoundaryMarginSkill}{Recover space along a boundary}{%
    \skword{require} \skword{not} crossing \skword{and} \skword{not} nearGoal\\
    side $\gets$ freeSideOppositeTightBoundary()\\
    \skword{if} safe(side): shift(side, marginCorrection)}
  \skillentry{28}{VisualCrosswalkSeekSkill}{Align with the painted crossing}{%
    \skword{require} crossing \skword{and} stopLine $\leq$ 8.5\\
    \skword{require} width $>$ 2.2 \skword{and} \skop{abs}(imageOffset) $\geq$ 0.12\\
    shiftBy(\skop{clip}($-$1.40 $\times$ imageOffset, $-$1.25, 1.25))}
  \skillentry{29}{SemanticSurfaceGuardSkill}{Avoid costly outdoor surfaces}{%
    \skword{require} outdoor \skword{and} hazard $\geq$ 0.8\\
    s $\gets$ cheaperSide(leftCost, rightCost)\\
    \skword{if} saving(s) $>$ 0.85 \skword{and} clear(s): shiftTo(s)}
  \skillentry{30}{CrosswalkIntersectionTopologySkill}{Narrow the path at an intersection}{%
    \skword{require} outdoor \skword{and} intersection \skword{and} \skword{not} waiting\\
    \skop{cap}(0.76 \skword{if} \skop{abs}(turn) $\geq$ 0.36 \skword{else} 0.94)\\
    slack, lookahead, temperature $\gets$ 0.38, 0.76, 0}
  \skillentry{31}{CrosswalkCornerAlignmentSkill}{Approach a sharp corner}{%
    \skword{require} mappedCorner \skword{and} bend $\geq$ 0.42 \skword{and} freeToGo\\
    \skop{cap}(0.58 \skword{if} bend $\geq$ 0.78 \skword{else} 0.70)\\
    lookahead $\gets$ \skop{min}(lookahead, 0.58)}
  \skillentry{32}{AdverseWeatherSkill}{Handle poor grip or sensor loss}{%
    \skword{require} grip $<$ 0.80 \skword{or} scanLoss $>$ 0.68 \skword{or} gpsGap $>$ 1.8\\
    \skop{cap}(0.80 \skword{if} grip $<$ 0.80 \skword{else} 0.90)\\
    radius $\gets$ \skop{max}(radius, 1.45)}
  \skillentry{33}{AntiLoopTopologicalSkill}{Penalize repeated detours}{%
    \skword{require} outdoor \skword{and} AStarActive\\
    \skword{require} loopDetected \skword{or} detourRatio $>$ 2.2\\
    taboo, commit $\gets$ \skop{max}(taboo, 2.6), \skop{max}(commit, 2.2)}
  \skillentry{36}{TurnAnticipationSkill}{Shorten lookahead before a bend}{%
    \skword{require} turnNear \skword{or} curvature $>$ 0.28\\
    lookahead, a $\gets$ 0.72, \skop{abs}(angle) \skword{if} turnNear \skword{else} 0.65\\
    \skop{cap}(\skop{clip}(0.90 $-$ 0.26 $\times$ a, 0.46, 0.82))}
  \skillentry{38}{LongHorizonGapForesightSkill}{Prefer an opening with depth}{%
    \skword{require} centerClosing \skword{and} gapDepth $\geq$ 2.6\\
    \skword{require} \skop{abs}(gapAngle) $\geq$ 0.18 \skword{and} safeSideExists\\
    bias, horizon $\gets$ gapOffset(), \skop{max}(horizon, 1.72)}
  \skillentry{40}{SidewalkClutterSlalomSkill}{Weave around static clutter}{%
    \skword{require} front $<$ 2.65 \skword{and} \skword{not} actorAhead\\
    side $\gets$ bestSide(clearance, gapDepth, lanePenalty)\\
    shift(side, 0.80 \skword{if} wide \skword{else} 0.56)}
  \bottomrule
  \end{tabular}
\end{table}

\clearpage
\begin{table}[!ht]
  \ContinuedFloat
  \caption[]{\textit{Continued.} Skills for obstacles, social encounters and recovery. The last three functions respect existing stops and yields. Here {\fontfamily{txtt}\selectfont ttc} is the estimated time to collision. The planner checks each request before execution.}
  \tbl\setlength{\tabcolsep}{3pt}
  \begin{tabular}{lcc}
  \toprule
  \tablehead Order & Function and purpose & Pseudocode\\
  \midrule
  \noalign{\vskip 2pt}
  \skillentry{44}{BlindOcclusionCreepSkill}{Slow at an occluded edge}{%
    \skword{require} hiddenEdge \skword{and} edgeDistance $\leq$ 3.2\\
    \skop{cap}(0.76)\\
    radius $\gets$ \skop{max}(radius, 1.40)}
  \skillentry{46}{IndoorDoorwayPrecisionSkill}{Center the robot in a doorway}{%
    \skword{require} indoor \skword{and} tightPassage\\
    d $\gets$ \skop{min}(left, 2) $-$ \skop{min}(right, 2)\\
    bias $\gets$ \skop{clip}(0.24 $\times$ d, $-$0.28, 0.28)}
  \skillentry{47}{IndoorTerminalPrecisionSkill}{Refine the final indoor approach}{%
    \skword{require} indoor \skword{and} (terminal \skword{or} tightRelaxedPlan)\\
    v $\gets$ \skop{clip}(v, 0.62, 0.72 \skword{if} terminal \skword{else} 0.76)\\
    slack, lookahead $\gets$ 0.20, 0.55}
  \skillentry{56}{CrossingFlowYieldSkill}{Yield to crossing traffic}{%
    c $\gets$ firstActorMovingAcrossPath()\\
    wait $\gets$ stuck $<$ 2.2 \skword{and} imminentConflict(c)\\
    \skop{cap}(0 \skword{if} wait \skword{else} approachSpeed(c))}
  \skillentry{60}{OncomingKeepRightSkill}{Pass an oncoming pedestrian}{%
    a $\gets$ firstOncomingWalker()\\
    s $\gets$ right \skword{if} a.leftOffset $\geq$ $-$0.20 \skword{else} left\\
    shift(checkLaneAndSpace(s, 1.05), passingStep)}
  \skillentry{64}{OvertakeSlowWalkerSkill}{Pass a slower walker}{%
    a $\gets$ slowWalkerAhead($-$0.10 $\leq$ speedFwd $\leq$ 0.78)\\
    s $\gets$ left \skword{if} a.leftOffset $\leq$ 0.15 \skword{else} right\\
    shift(checkLaneAndSpace(s, 1.10), overtakingStep)}
  \skillentry{68}{FrontObstacleCourtesySkill}{Wait for a person directly ahead}{%
    a $\gets$ firstWalkerAhead()\\
    hold $\gets$ moving(a) \skword{and} stuck $<$ 3 \skword{and} conflict(a)\\
    wait, v $\gets$ wait \skword{or} hold, 0 \skword{if} hold \skword{else} limitFor(a)}
  \skillentry{70}{FlankShoulderGuardSkill}{Protect the space beside a person}{%
    f $\gets$ firstFlanker(surfaceGap $<$ 0.95)\\
    \skword{if} roomAway(f) $<$ 0.85: pauseOrCreep(f, 0.24)\\
    \skword{else}: shiftAway(f)}
  \skillentry{72}{StationaryCrowdGroupDetourSkill}{Detour around a group}{%
    g $\gets$ firstGroup() \skword{or} clusterOfSlowWalkers(n $\geq$ 2)\\
    s $\gets$ checkLaneAndSpace(awayFrom(g.center), 1.10)\\
    shift(s, 1.05 \skword{if} wide \skword{else} 0.62)}
  \skillentry{76}{FastCyclistEvadeSkill}{Respond to a fast cyclist}{%
    b $\gets$ firstBikeOrFastWalker()\\
    \skword{require} b.ttc $\leq$ 3.6 \skword{or} b.distance $\leq$ 5\\
    \skword{if} freeToYield(b): \skop{cap}(0 \skword{if} conflict(b) \skword{else} 0.36)}
  \skillentry{82}{WorkZoneAndWaterGuardSkill}{Bypass a work zone}{%
    \skword{require} workZoneAhead\\
    s $\gets$ bestSide(frontClear, sideClear, lanePenalty)\\
    shift(s, 0.95 \skword{if} wide \skword{else} 0.58)}
  \skillentry{83}{PredictivePassingSkill}{Choose a passage with room to pass}{%
    d $\gets$ \skop{argmin}(passCost, feasibleShifts)\\
    \skword{require} groundSeen(d) \skword{or} gap(d) $\geq$ 0.50\\
    bias, temperature $\gets$ offset(d), 0}
  \skillentry{84}{BottleneckYieldSkill}{Wait for a moving obstacle to clear}{%
    \skword{require} closing \skword{and} stuck $<$ 2.5\\
    \skword{require} \skword{not} feasibleGapAbove(0.50)\\
    wait, v, temperature $\gets$ true, 0, 0}
  \skillentry{90}{CrosswalkRuleSkill}{Stop at a controlled crossing}{%
    \skword{require} stopSignal(conf $\geq$ 0.48) \skword{and} lineInRange(10.5)\\
    hold $\gets$ held \skword{or} line $<$ (3.4 \skword{if} crossing \skword{else} 3.0)\\
    \skop{cap}(0 \skword{if} hold \skword{else} 0.50)}
  \skillentry{95}{AntiOscillationBreakoutSkill}{Commit to one escape direction}{%
    \skword{require} freeToGo \skword{and} oscillating \skword{and} noActorNear\\
    bias $\gets$ bestOffset(gap, clearance, lanePenalty)\\
    commit, taboo $\gets$ 2.40, 3.00}
  \skillentry{96}{OnlineDeadEndEscapeSkill}{Follow the map out of a dead end}{%
    \skword{require} AStarActive \skword{and} freeToGo \skword{and} detourNeeded\\
    step $\gets$ 0.55 \skword{if} indoor \skword{else} 0.85\\
    bias $\gets$ step \skword{if} subgoalAngle $\geq$ 0 \skword{else} $-$step}
  \skillentry{100}{SmartSafeRecoverySkill}{Request reverse motion if safe}{%
    \skword{require} freeToGo \skword{and} stuck $\geq$ 2.2 \skword{and} \skword{not} nearGoal\\
    \skword{require} \skword{not} movingActorAhead\\
    reverse $\gets$ stuck $\geq$ 2.6 \skword{and} front $<$ 1.15 \skword{and} noOneNear}
  \bottomrule
  \end{tabular}
\end{table}

\noindent Distances are in meters, speeds in meters per second, times in seconds and angles in radians. A wide corridor exceeds 2.4 meters. The lateral bias is positive to the left. With coarse guidance, a shift starts at the current offset from the path. Under precise guidance it starts at the centerline. Each skill limits the size of its shift.

\clearpage
\section{Implementation and scoring}\label{apdx:impl}

\independent{\textbf{CityNav observations.}}
The Go2 configuration provides a forward camera, aligned metric depth at $144\times256$ pixels, a planar scan with 361 rays over $240^\circ$ and precise position and inertial measurements.
The scan originates ahead of the body center.
The planner compensates for that offset when estimating clearance and uses a rolling map to retain evidence about obstacles that have left the field of view.
Only the map track supplies a public map.

\independent{\textbf{Guidance.}}
The waypoint, map and precise tracks use nominal corridor widths of 9.0, 6.5 and 1.8 meters, respectively.
The map track provides a $256\times256$ static image and sparse corner coordinates.
When at least two such coordinates are available, CoCo uses them to define the local route in place of the coarse line.
The geometry used by the evaluator to test a lane entry remains separate from the route supplied to the controller.

\independent{\textbf{Candidate passages.}}
For Eq.~\ref{eq:passage} we sample 14 distances from 0.3 to 4.2 m.
The shift follows $\phi(s)=u^2(3-2u)$ with $u=\min(1,s/2.4)$.
Nine offsets are spaced by 0.40 m under coarse guidance and 0.20 m under precise guidance.
We predict motion for up to two seconds and measure clearance between body boundaries.

A ground sample passes if the height inferred from depth is within 6.5 cm of the expected ground plane.
We require support at 60\% of the sampled distances between 1.8 and 3.3 m for each of three traces at lateral offsets $0$ and $\pm0.9r$.
This evidence extends the permitted shift from $2r$ to $3r$ when the current course has no closing conflict.

\independent{\textbf{Point goals.}}
The external adapter converts posed depth to a planar scan and updates an occupancy grid.
For outdoor navigation it adds semantic evidence on a 0.25 m grid.
The adapter expresses a target as forward and left displacement and returns waypoints as right and forward displacement.
It can follow a verified segment of the A* route when local arc tracking would cut across the inside of a bend.
Tab.~\ref{tab:settings} gives the settings for Section~\ref{sec:method}.

\begin{table}[!ht]
  \caption{Selected implementation settings. The command rate applies to the CityNav runs of CoCo. Outdoor costs assume a street with sidewalks and ordinary tracking. Road weights scale evidence for a motor lane.}
  \label{tab:settings}
  \tbl
  \begin{tabular}{lcc}
  \toprule
  \tablehead
  Quantity & Setting & Application\\
  \midrule
  Control period & 0.10 s & CityNav command update\\
  Maximum control steps & 6,000 & CityNav step limit for CoCo\\
  Clearance for realignment & 3.6 m & Distance to a nearby actor\\
  $c_{\rm walk},c_{\rm cross}$ & 1.00, 1.40 & Sidewalk and crossing costs\\
  $c_{\rm unknown}$ & 3.55 & Unobserved surface\\
  Road weights & 11.5 and 22.0 & Outside and inside intersections\\
  $\lambda$ & 16.0 & Directed departure penalty\\
  Corner step cap & 0.52 m & Dense sampling at a bend\\
  Nominal clearance & 0.18 m indoors, 0.34 m outdoors & Waypoint checks\\
  \bottomrule
  \end{tabular}
\end{table}

\independent{\textbf{CityNav composite index.}}
Let $Q$ denote the mean safety score and $Z$ the percentage of journeys without a critical event.
With SR and SPL on the percentage scale in Section~\ref{sec:scoring}, the CityNav composite index is
\begin{equation}\label{eq:cni}
  {\rm CNI}=\frac{7\,{\rm SR}+3\,{\rm SPL}+5\,Q+3\,Z}{18}.
\end{equation}
CoCo scores 54.62 on this index.
A high value of $Z$ can reflect prolonged waiting, so we also report the fraction of journeys that end in a timeout and the mean progress along the assigned route.

\independent{\textbf{Matching the route guidance.}}
Tab.~\ref{tab:matched} pairs task identifiers, seeds and guidance on Track A.
CoCo records more safe arrivals than FlowPilot in 24 of the 32 districts, ties in three and records fewer in five.
We compute SPL from the reference distance and realized path length recorded for each policy on each of the paired journeys.

\begin{table}[!ht]
  \caption{Paired results on CityNav test routes assigned to Track A. Safe and Critical count safe arrivals and journeys with a critical event. SR and SPL are percentages. Time is the mean computation per step in milliseconds.}
  \label{tab:matched}
  \tbl\setlength{\tabcolsep}{10pt}
  \begin{tabular}{l*{5}{c}}
  \toprule
  \tablehead
  Policy & Safe\up & SR\up & SPL\up & Critical\dn & Time\dn\\
  \midrule
  CityWalker~\citep{CityWalker} & 3 & 1.28 & 1.25 & 223 & 78.32 \\
MBRA~\citep{MBRA} & 1 & 0.43 & 0.43 & 233 & 25.17 \\
S2E-BC~\citep{S2E} & 2 & 0.85 & 0.80 & 208 & 39.47 \\
X-NavDP~\citep{XNavDP} & 6 & 2.55 & 2.31 & 229 & 180.58 \\
SocialNav~\citep{SocialNav} & 0 & 0.00 & 0.00 & 232 & 101.86 \\
FlowPilot~\citep{FlowPilot} & 22 & 9.36 & 9.28 & 211 & 23.62 \\
\rowcolor{TblOurs} \ours{CoCo} & \ours{82} & \ours{34.89} & \ours{34.88} & \ours{79} & \ours{72.93} \\
 
  \bottomrule
  \end{tabular}
\end{table}

\clearpage
\section{CityNav results by metric}\label{apdx:full}

Tab.~\ref{tab:full} and Tab.~\ref{tab:cost} group the 38 configurations in Tab.~\ref{tab:citymain} by control interface.
The six learned policies receive sparse goals on all journeys. S2E uses the behavior cloning checkpoint.
The local controllers and text agents run without image rendering.
Text agents receive a structured description of the local state. Visual agents also receive the marked image and the public map when available.
The paired runs vary prompts and action formats.

\begin{table}[!htbp]
  \caption{CityNav arrival and conduct. ARR gives arrivals before the score filter (\%). NE is the remaining route length in meters. Veh.\ counts car collisions. JWR measures entry into a motor lane outside a crossing. SVR covers violations at traffic signals, stop signs and entrances to restricted areas along the route.}
  \label{tab:full}
  \widetbl{2.74pt}\renewcommand{\arraystretch}{1.045}
  \begin{tabular}{l*{13}{c}}
  \toprule
  \tablehead
  &\multicolumn{3}{c}{\textit{Final state}} & \multicolumn{7}{c}{\textit{Safety and compliance (\%)}} & \multicolumn{3}{c}{\textit{Social behavior}}\\
  \tablehead
  Policy & ARR\up & NE\dn & Score\up & ZCR\up & Static\dn & Ped.\dn & Bike\dn & Veh.\dn & JWR\dn & SVR\dn & PS\dn & NM\dn & GCR\dn\\
  \midrule
  \policygroup{14}{GoalBand}{Learned goal policies}
CityWalker~\citep{CityWalker} & 1.2 & 115.95 & 77.42 & 4.6 & 52.0 & 17.8 & 2.0 & 0.6 & 11.2 & 12.0 & 3.38 & 3.60 & 0.022 \\
MBRA~\citep{MBRA} & 0.8 & 113.26 & 76.80 & 1.0 & 47.4 & 13.8 & 2.4 & 0.4 & 13.4 & 21.6 & 1.10 & 0.51 & 0.026 \\
S2E-BC~\citep{S2E} & 1.2 & 111.25 & 78.59 & 10.8 & 42.6 & 16.0 & 2.8 & 0.8 & 8.4 & 18.6 & 1.76 & 1.00 & 0.008 \\
X-NavDP~\citep{XNavDP} & 2.8 & 113.58 & 78.67 & 2.8 & 52.4 & 7.4 & 1.6 & 0.2 & 24.0 & 11.8 & 0.55 & 0.28 & 0.012 \\
SocialNav~\citep{SocialNav} & 0.0 & 127.38 & 78.26 & 1.0 & 71.2 & 7.2 & 1.6 & 0.4 & 16.0 & 3.2 & 0.50 & 0.25 & 0.022 \\
FlowPilot~\citep{FlowPilot} & 8.0 & 97.10 & 80.40 & 8.8 & 31.4 & 11.2 & 1.6 & 0.2 & 7.6 & 39.2 & 1.27 & 0.57 & 0.018 \\
\policygroup{14}{LocalBand}{Local planners}
DWA~\citep{DWA} & 7.2 & 94.44 & 86.08 & 28.8 & 16.6 & 1.2 & 1.4 & 0.2 & 7.8 & 44.0 & 8.86 & 3.06 & 0.044 \\
ORCA~\citep{ORCA} & 10.2 & 92.96 & 85.53 & 30.4 & 13.6 & 4.2 & 0.6 & 0.0 & 8.6 & 42.6 & 9.15 & 2.55 & 0.044 \\
\policygroup{14}{TextBand}{Text agents}
R1-Distill-Qwen-32B & 1.2 & 107.21 & 83.08 & 41.8 & 23.0 & 3.8 & 3.2 & 0.0 & 13.0 & 15.2 & 7.65 & 2.34 & 0.034 \\
GLM-4-32B-0414 & 2.8 & 103.59 & 78.16 & 22.2 & 30.4 & 4.4 & 1.4 & 0.0 & 15.2 & 26.4 & 4.01 & 1.42 & 0.032 \\
Llama-3.1-8B & 0.0 & 114.09 & 77.57 & 13.6 & 37.4 & 5.8 & 2.4 & 0.0 & 21.0 & 19.8 & 1.76 & 0.74 & 0.018 \\
Llama-3.3-70B & 2.4 & 108.85 & 82.80 & 40.6 & 20.0 & 3.6 & 2.0 & 0.0 & 12.0 & 21.8 & 5.93 & 1.90 & 0.030 \\
Qwen2.5-7B & 0.0 & 118.11 & 77.27 & 20.4 & 35.2 & 2.6 & 2.0 & 0.0 & 22.4 & 17.4 & 4.16 & 1.35 & 0.022 \\
Qwen3-14B & 0.0 & 114.02 & 78.83 & 18.4 & 37.6 & 5.2 & 1.6 & 0.0 & 17.2 & 20.0 & 3.08 & 1.17 & 0.026 \\
Qwen3-30B-A3B & 0.2 & 114.22 & 77.70 & 13.6 & 39.4 & 4.6 & 1.8 & 0.0 & 21.2 & 19.4 & 2.39 & 0.89 & 0.020 \\
Qwen3-32B & 0.6 & 109.74 & 78.48 & 16.6 & 37.8 & 5.2 & 1.8 & 0.2 & 16.4 & 22.0 & 2.92 & 0.93 & 0.022 \\
Qwen3-8B & 0.4 & 115.96 & 75.58 & 15.4 & 35.6 & 3.6 & 1.6 & 0.0 & 25.4 & 18.4 & 2.47 & 0.93 & 0.014 \\
\policygroup{14}{DirectBand}{Vision--language agents (Direct)}
Qwen3.8-27B & 2.2 & 108.16 & 79.57 & 25.8 & 33.0 & 5.6 & 1.4 & 0.0 & 15.4 & 18.8 & 4.66 & 1.20 & 0.020 \\
Qwen3.5-4B & 0.4 & 114.05 & 81.69 & 31.8 & 30.6 & 4.0 & 1.6 & 0.2 & 19.4 & 12.4 & 4.17 & 1.08 & 0.026 \\
Qwen3.5-27B & 1.6 & 109.69 & 78.46 & 25.8 & 32.0 & 9.0 & 1.8 & 0.0 & 15.0 & 16.4 & 3.26 & 0.95 & 0.018 \\
Qwen3.5-9B & 0.4 & 112.69 & 78.02 & 18.8 & 34.4 & 6.0 & 1.6 & 0.0 & 21.8 & 17.4 & 1.97 & 0.64 & 0.032 \\
Qwen3.6-35B-A3B-FP8 & 1.6 & 112.09 & 78.24 & 21.0 & 33.6 & 7.4 & 1.8 & 0.0 & 18.2 & 18.2 & 2.48 & 0.98 & 0.022 \\
Gemma-3-27B-IT & 0.0 & 114.26 & 78.84 & 19.8 & 35.2 & 6.4 & 1.8 & 0.0 & 22.4 & 14.4 & 2.29 & 0.72 & 0.020 \\
Qwen2.5-VL-3B & 0.0 & 115.57 & 81.01 & 14.6 & 34.6 & 6.0 & 1.4 & 0.0 & 20.6 & 22.8 & 1.76 & 0.68 & 0.024 \\
Qwen3.5-0.8B & 0.0 & 125.50 & 81.00 & 24.4 & 36.4 & 2.8 & 1.6 & 0.0 & 27.2 & 7.6 & 1.80 & 0.58 & 0.018 \\
Qwen3.5-2B & 0.0 & 128.57 & 85.37 & 46.6 & 27.0 & 4.2 & 1.6 & 0.0 & 15.6 & 5.0 & 2.24 & 1.41 & 0.012 \\
Qwen2.5-VL-7B & 0.0 & 115.43 & 78.04 & 13.8 & 35.6 & 6.4 & 2.0 & 0.0 & 21.6 & 20.8 & 1.79 & 0.63 & 0.016 \\
\policygroup{14}{PlanBand}{Vision--language agents (Plan)}
Qwen3.8-27B & 16.6 & 82.43 & 83.06 & 37.0 & 14.0 & 10.4 & 1.6 & 0.0 & 8.2 & 28.8 & 4.73 & 2.00 & 0.028 \\
Qwen3.5-4B & 15.2 & 84.67 & 81.67 & 33.4 & 13.8 & 10.4 & 2.0 & 0.2 & 8.6 & 31.6 & 5.06 & 1.97 & 0.020 \\
Qwen3.5-27B & 15.0 & 83.46 & 81.24 & 36.8 & 14.0 & 9.6 & 2.4 & 0.0 & 9.4 & 27.8 & 5.98 & 2.14 & 0.040 \\
Qwen3.5-9B & 14.0 & 83.65 & 79.02 & 28.0 & 13.6 & 13.2 & 2.4 & 0.2 & 10.6 & 32.0 & 3.90 & 1.79 & 0.028 \\
Qwen3.6-35B-A3B-FP8 & 12.4 & 88.99 & 80.28 & 23.6 & 14.4 & 13.6 & 2.8 & 0.0 & 8.2 & 37.4 & 4.01 & 1.79 & 0.026 \\
Gemma-3-27B-IT & 12.8 & 90.03 & 82.15 & 36.8 & 14.0 & 11.2 & 1.8 & 0.0 & 8.0 & 28.2 & 4.91 & 1.96 & 0.020 \\
Qwen2.5-VL-3B & 11.6 & 90.21 & 81.17 & 29.4 & 14.2 & 12.0 & 2.2 & 0.0 & 8.2 & 34.0 & 3.87 & 1.68 & 0.028 \\
Qwen3.5-0.8B & 9.8 & 94.09 & 79.37 & 18.0 & 14.2 & 12.4 & 1.8 & 0.2 & 6.6 & 46.8 & 3.15 & 1.46 & 0.032 \\
Qwen3.5-2B & 9.2 & 93.48 & 79.58 & 18.0 & 14.4 & 11.0 & 1.6 & 0.2 & 8.2 & 46.6 & 3.35 & 1.26 & 0.036 \\
Qwen2.5-VL-7B & 3.8 & 114.00 & 92.90 & 78.4 & 8.4 & 3.4 & 0.2 & 0.0 & 3.8 & 5.8 & 5.48 & 1.71 & 0.014 \\
\policygroup{14}{CodeBand}{Code-only policy (ours)}
\rowcolor{TblOurs} \ours{CoCo} & \ours{34.2} & \ours{49.67} & \ours{88.32} & \ours{68.6} & \ours{11.8} & \ours{4.2} & \ours{1.4} & \ours{0.2} & \ours{5.4} & \ours{8.4} & \ours{16.59} & \ours{6.46} & \ours{0.106} \\
 
  \bottomrule
  \end{tabular}
\end{table}

\independent{\textbf{Exposure along a journey.}}
PS measures personal space exposure in person seconds.
NM and GCR count near misses and group intrusions per journey.
CoCo's median exposure is 3.75 person seconds and its mean is 16.59.
The 50 journeys with the greatest exposure account for 66.0\% of the total across the test split.

\begin{table}[!htbp]
  \caption{CityNav motion and computation. Soft counts noncritical violations. Jerk is mean absolute jerk. Rev.\ and Yaw count reversals and changes in turning direction. Step and P95 are means of per-journey statistics. We first measure the mean and 95th percentile of computation time per step within each journey.}
  \label{tab:cost}
  \widetbl{4.56pt}\renewcommand{\arraystretch}{1.045}
  \begin{tabular}{l*{10}{c}}
  \toprule
  \tablehead
  & \textit{Rules} & \multicolumn{4}{c}{\textit{Motion}} & \multicolumn{2}{c}{\textit{Time (ms)}} & \multicolumn{3}{c}{\textit{Per episode}}\\
  \tablehead
  Policy & Soft\dn & Jerk\dn & Rev.\dn & Yaw\dn & Revisit\dn & Step\dn & P95\dn & Calls\dn & Tokens\dn & Wall (s)\dn\\
  \midrule
  \policygroup{11}{GoalBand}{Learned goal policies}
CityWalker~\citep{CityWalker} & 0.04 & 5.34 & 0.00 & 1.86 & 53.9 & 78.39 & 89.23 & 0.00 & 0.0 & 50.6 \\
MBRA~\citep{MBRA} & 0.06 & 3.08 & 0.00 & 0.01 & 6.5 & 24.77 & 39.68 & 0.00 & 0.0 & 25.0 \\
S2E-BC~\citep{S2E} & 0.03 & 7.43 & 0.00 & 11.80 & 28.2 & 39.60 & 53.79 & 0.00 & 0.0 & 37.2 \\
X-NavDP~\citep{XNavDP} & 0.07 & 7.42 & 0.00 & 0.79 & 8.6 & 180.70 & 383.89 & 0.00 & 0.0 & 81.9 \\
SocialNav~\citep{SocialNav} & 0.04 & 2.53 & 0.00 & 0.02 & 31.1 & 102.04 & 572.92 & 0.00 & 0.0 & 32.2 \\
FlowPilot~\citep{FlowPilot} & 0.03 & 7.48 & 0.00 & 0.05 & 86.3 & 23.70 & 29.44 & 0.00 & 0.0 & 76.1 \\
\policygroup{11}{LocalBand}{Local planners}
DWA~\citep{DWA} & 0.03 & 10.20 & 0.00 & 3.18 & 40.4 & 9.20 & 11.30 & 0.00 & 0.0 & 22.8 \\
ORCA~\citep{ORCA} & 0.06 & 2.93 & 0.00 & 6.55 & 22.5 & 6.85 & 8.65 & 0.00 & 0.0 & 16.6 \\
\policygroup{11}{TextBand}{Text agents}
R1-Distill-Qwen-32B & 0.32 & 3.65 & 0.54 & 0.84 & 58.6 & 3551.17 & 30163.86 & 106.39 & 159920.8 & 3005.6 \\
GLM-4-32B-0414 & 0.38 & 2.98 & 0.01 & 0.45 & 23.3 & 344.03 & 2647.09 & 73.26 & 68144.4 & 201.0 \\
Llama-3.1-8B & 0.23 & 2.58 & 0.00 & 0.19 & 15.0 & 134.70 & 982.59 & 47.49 & 46079.0 & 54.4 \\
Llama-3.3-70B & 0.28 & 2.03 & 0.00 & 0.08 & 29.6 & 419.37 & 3264.55 & 66.31 & 63554.1 & 220.7 \\
Qwen2.5-7B & 0.37 & 2.79 & 0.00 & 0.19 & 34.9 & 126.74 & 915.95 & 55.88 & 54125.6 & 60.1 \\
Qwen3-14B & 0.22 & 2.45 & 0.00 & 0.15 & 19.7 & 244.02 & 1848.74 & 52.77 & 50862.9 & 104.9 \\
Qwen3-30B-A3B & 0.24 & 2.92 & 0.00 & 0.18 & 15.1 & 88.15 & 645.41 & 46.18 & 44355.3 & 37.5 \\
Qwen3-32B & 0.21 & 2.75 & 0.00 & 0.18 & 16.6 & 351.64 & 2665.51 & 54.18 & 52331.5 & 150.7 \\
Qwen3-8B & 0.37 & 3.33 & 0.00 & 0.24 & 16.9 & 147.84 & 1009.70 & 46.91 & 45146.1 & 55.1 \\
\policygroup{11}{DirectBand}{Vision--language agents (Direct)}
Qwen3.8-27B & 0.31 & 2.37 & 0.00 & 0.19 & 28.1 & 218.84 & 1656.88 & 69.07 & 77797.5 & 138.1 \\
Qwen3.5-4B & 0.27 & 1.96 & 0.00 & 0.16 & 33.6 & 82.69 & 602.49 & 61.59 & 69140.2 & 59.5 \\
Qwen3.5-27B & 0.31 & 2.90 & 0.00 & 0.26 & 25.4 & 220.69 & 1667.86 & 62.33 & 69567.8 & 126.4 \\
Qwen3.5-9B & 0.29 & 2.29 & 0.00 & 0.15 & 19.9 & 133.46 & 988.06 & 52.54 & 58934.5 & 72.6 \\
Qwen3.6-35B-A3B-FP8 & 0.28 & 2.54 & 0.00 & 0.15 & 20.7 & 81.56 & 576.89 & 54.71 & 61201.2 & 52.1 \\
Gemma-3-27B-IT & 0.23 & 3.23 & 0.00 & 0.18 & 25.4 & 247.93 & 1889.42 & 52.70 & 72073.5 & 118.6 \\
Qwen2.5-VL-3B & 0.09 & 2.18 & 0.00 & 0.18 & 17.3 & 73.89 & 513.45 & 50.34 & 59007.5 & 44.7 \\
Qwen3.5-0.8B & 0.19 & 4.34 & 0.00 & 1.88 & 26.9 & 42.30 & 271.90 & 64.40 & 72670.4 & 39.7 \\
Qwen3.5-2B & 0.24 & 13.36 & 0.00 & 3.26 & 62.5 & 55.70 & 377.71 & 161.79 & 188064.6 & 100.4 \\
Qwen2.5-VL-7B & 0.18 & 2.63 & 0.00 & 0.21 & 15.7 & 120.47 & 860.11 & 47.54 & 55688.9 & 58.6 \\
\policygroup{11}{PlanBand}{Vision--language agents (Plan)}
Qwen3.8-27B & 0.33 & 6.52 & 0.03 & 1.12 & 37.1 & 258.83 & 1870.42 & 111.14 & 131330.0 & 238.3 \\
Qwen3.5-4B & 0.36 & 6.27 & 0.01 & 1.17 & 32.0 & 97.96 & 675.72 & 108.18 & 128069.8 & 102.2 \\
Qwen3.5-27B & 0.44 & 6.49 & 0.02 & 0.87 & 36.4 & 254.91 & 1828.03 & 113.51 & 133717.3 & 237.6 \\
Qwen3.5-9B & 0.38 & 7.27 & 0.00 & 1.26 & 29.6 & 151.77 & 1079.04 & 103.29 & 121709.9 & 139.9 \\
Qwen3.6-35B-A3B-FP8 & 0.27 & 7.19 & 0.00 & 1.32 & 27.7 & 98.35 & 668.79 & 93.15 & 110210.5 & 89.6 \\
Gemma-3-27B-IT & 0.34 & 6.84 & 0.00 & 1.00 & 37.8 & 275.59 & 2007.51 & 101.94 & 142714.6 & 231.1 \\
Qwen2.5-VL-3B & 0.27 & 6.73 & 0.00 & 0.88 & 29.3 & 86.90 & 582.14 & 97.46 & 119989.5 & 82.6 \\
Qwen3.5-0.8B & 0.24 & 6.95 & 0.00 & 0.99 & 21.6 & 51.75 & 306.37 & 86.55 & 102133.0 & 49.7 \\
Qwen3.5-2B & 0.24 & 6.97 & 0.00 & 1.11 & 21.9 & 73.86 & 470.82 & 85.04 & 101212.5 & 62.6 \\
Qwen2.5-VL-7B & 0.20 & 3.55 & 0.00 & 0.07 & 66.2 & 135.05 & 969.50 & 89.45 & 109807.5 & 111.1 \\
\policygroup{11}{CodeBand}{Code-only policy (ours)}
\rowcolor{TblOurs} \ours{CoCo} & \ours{0.54} & \ours{6.05} & \ours{0.01} & \ours{14.66} & \ours{71.4} & \ours{69.69} & \ours{155.74} & \ours{0.00} & \ours{0.0} & \ours{341.7} \\
 
  \bottomrule
  \end{tabular}
\end{table}

\Needspace{6\baselineskip}
\independent{\textbf{Decision time and journey duration.}}
The clock pauses at each decision. All 38 runs therefore record zero ticks of delay.
Revisit is a percentage. Calls and Tokens count online model use. Wall gives mean elapsed seconds per journey.
Qwen3.8-27B with a planner averages 111.14 model calls per journey and 258.83 ms per step.
CoCo averages 69.69 ms per step without an online model call.
The mean journey takes 238.3 seconds of wall time for the agent and 341.7 seconds for CoCo, reflecting the number of decisions each controller makes before termination.

\independent{\textbf{Stopping conditions.}}
Both controllers issue commands at 10 Hz.
The agent runs for up to 300 simulated seconds and stops early for lack of progress on 98 of its 102 timed out journeys.
CoCo follows the task clock for up to 6,000 decisions.
Of its 172 timeouts, 169 exhaust the allotted time and three reach the step limit.
Three additional arrivals finish below the safety threshold of 70 points with scores of 46, 60 and 68.

\clearpage
\section{Outdoor results by scene}\label{apdx:scenes}

Tab.~\ref{tab:scenes} separates failure to arrive from arrival with too many collision steps.
Together the two scenes \texttt{cross2} and \texttt{cross3} account for nine of the nineteen arrivals over budget.
In both scenes CoCo reaches every target.
In \texttt{cross1}, it also reaches every target and meets the collision criterion on all fifteen.
The gap between the three scenes emerges only when the evaluator also counts collisions along the way to each target.

\begin{table}[!ht]
  \caption{Outdoor PointBench results for 15 tasks per scene. Scored arrivals satisfy the collision budget. Over counts arrivals with at least three collision steps and Missed counts tasks that end outside the goal radius.}
  \label{tab:scenes}
  \tbl\renewcommand{\arraystretch}{1.22}
  \begin{tabular}{l*{5}{c}}
  \toprule
  \tablehead
  Scene & Arrived\up & Scored\up & Over\dn & Missed\dn & SPL (\%)\up\\
  \midrule
  20260212160022 & 15 & 15 & 0 & 0 & 99.98 \\
20260212163520 & 15 & 15 & 0 & 0 & 100.00 \\
20260227165628 & 15 & 14 & \cellcolor{DirectBand!46!white}1 & 0 & 77.42 \\
20260227170203 & 15 & 15 & 0 & 0 & 89.12 \\
20260316153248 & 13 & 12 & \cellcolor{DirectBand!46!white}1 & \cellcolor{DirectBand!60!white}2 & 79.91 \\
20260317150652 & 14 & 13 & \cellcolor{DirectBand!46!white}1 & \cellcolor{DirectBand!46!white}1 & 85.09 \\
20260318lvdisoho & 15 & 13 & \cellcolor{DirectBand!60!white}2 & 0 & 85.55 \\
20260319120452 & 15 & 12 & \cellcolor{DirectBand!74!white}3 & 0 & 80.00 \\
cross1 & 15 & 15 & 0 & 0 & 93.30 \\
cross2 & 15 & 10 & \cellcolor{DirectBand!100!white}5 & 0 & 64.86 \\
cross3 & 15 & 11 & \cellcolor{DirectBand!88!white}4 & 0 & 68.94 \\
cross\_2512\_1 & 14 & 13 & \cellcolor{DirectBand!46!white}1 & \cellcolor{DirectBand!46!white}1 & 78.47 \\
cross\_2512\_12 & 15 & 14 & \cellcolor{DirectBand!46!white}1 & 0 & 91.18 \\
park1 & 15 & 15 & 0 & 0 & 100.00 \\
park2 & 15 & 15 & 0 & 0 & 100.00 \\
 
  \midrule
  \rowcolor{PlanBand} All scenes & 221 & 202 & 19 & 4 & 86.26\\
  \bottomrule
  \end{tabular}
\end{table}

\begin{figure}[!htbp]
  \plot{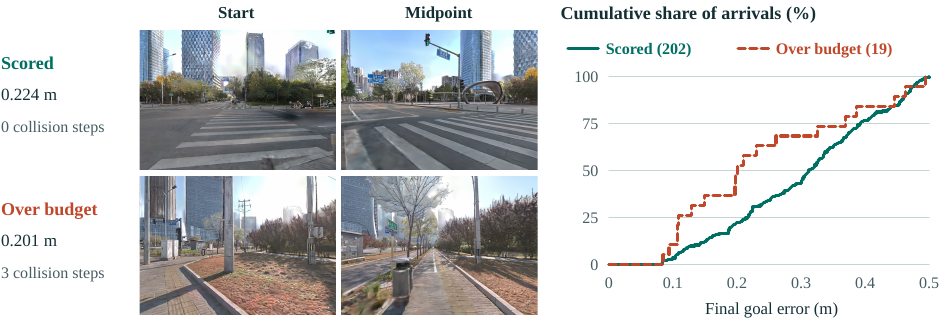}
  \caption{\textbf{Outdoor PointBench failures frequently stop within goal radius after brief curb-edge contact.} Reference views at two crossings show CoCo's final error and collision steps, while cumulative curves plot the share of arrivals stopping within each stopping-distance error threshold across all scenes.}
  \label{fig:cases}
\end{figure}

\independent{\textbf{Two crossings.}}
We selected the cases in Fig.~\ref{fig:cases} to compare a clean arrival with an arrival at the minimum failing collision count.
On \texttt{cross1/traj\_9}, the robot travels 35.34 m and stops 0.224 m from the target.
On \texttt{cross3/traj\_6}, it travels 27.60 m and stops 0.201 m from the target.
The second path accumulates three collision steps over approximately 0.66 m, which is enough to change the score despite the small final error.

\independent{\textbf{Interpreting collisions.}}
An outdoor collision step can correspond to entering a region marked as impassable on the evaluation map even when the depth image shows level ground.
A curb or the edge of a painted crossing can therefore matter as much as a physical obstacle.
The policy estimates those boundaries from its own observations.
The evaluator uses its independent map to determine which steps count toward the collision budget.

\FloatBarrier
\clearpage
\section{Controlled experiments on motion and policy revision}\label{apdx:protocol}

\subsection{Passage width and speed around a group}\label{sec:family}

The detour in Fig.~\ref{fig:teaser} illustrates one way to pass a group.
To measure the range of acceptable paths, we use an independent feedback controller to vary the lateral offset and throttle on the same waterfront sidewalk.
For each robot profile, we compare lateral offsets at fixed throttle by the events they produce.

\begin{figure}[!htbp]
  \plot{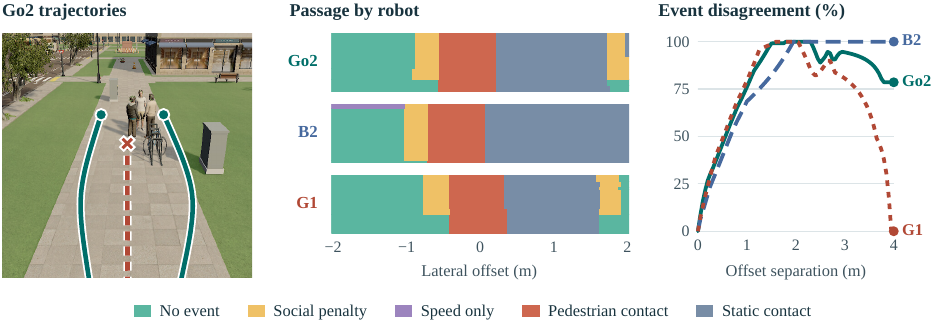}
  \caption{\textbf{Event signatures remain locally invariant inside admissible passages yet shift abruptly across speed and clearance boundaries.} Go2 paths appear at throttle 0.42, each robot map summarizes 2,268 trials from throttle 0.34 to 0.88, and curves report the fraction of equal-throttle offset pairs with distinct event sets.}
  \label{fig:conduct}
\end{figure}

\independent{\textbf{Waterfront sweep.}}
We initialize each of Go2, B2 and G1 on \texttt{waterfront-01-s14} in the outdoor domain.
Let $u$ denote forward travel along the initial heading, $v$ the signed displacement to the right and $d$ the target displacement, all in meters.
For each of 81 values of $d$ from $-2$ to $2$ m we run one trial at each of 28 normalized throttle settings from 0.34 to 0.88 in increments of 0.02.
We use the following lateral reference,
\begin{equation}
 v^\star(u)=\tfrac{d}{2}\big[1-\cos\big(\pi\min\{1,(u+1.6)/8\}\big)\big].
\end{equation}
The steering command is 1.45 times the difference between $\arctan((v^\star-v)/1.6)$ and the heading relative to the initial direction.
The simulator clips the command to its input range and integrates motion at 20 Hz.
We allow 45 seconds to reach 15 m. Every trial reaches the target or incurs a critical event.
For a separation of $k$ grid intervals in Fig.~\ref{fig:conduct}, each profile contributes $28(81-k)$ pairs.
The curves count each event type once per trial, retaining simultaneous penalties. The maps show contact first, then social penalties and finally speeding alone.

\independent{\textbf{Local agreement.}}
At a separation of 5 cm only 494 of 6,720 pairs differ in their event sets.
At 50 cm the fraction rises to 44.7\%.
Yet for G1 the two most distant offsets agree at \emph{every} throttle.
Fig.~\ref{fig:conduct} shows how a robot can pass on either side of the same group.
A measure of agreement based on proximity to a demonstrated path would assign the largest discrepancy to two behaviors that the event evaluator treats identically.

\independent{\textbf{The cost of pace.}}
At throttle 0.42 the Go2 passes without an event for every sampled offset from $-2.00$ to $-0.60$ m and from $1.75$ to $2.00$ m.
At 0.68 the left passage contracts to $[-2.00,-0.90]$ m and the right passage has no unpenalized sample.
Eleven trials avoid contact but incur a personal space or yielding penalty.
The distinction between these passages depends on the speed of approach as well as the space occupied by the robot.

\subsection{Policy revision and replay}

\independent{\textbf{Sampling and replay.}}
Within each split we take synthetic social episodes in order of increasing route length, preserving manifest order for ties.
The first six training journeys supply experience.
The first eight validation journeys form the selection set and the next eight form the reserve.
We use the 32 reference skills with environment seed 1729 and planner seeds 1729 through 1733.
Tab.~\ref{tab:seeds} shows the outcomes at each seed.

\begin{table}[!ht]
  \caption{Repeated journeys with the reference library and image rendering disabled. Each column changes the planner seed. A check marks a safe arrival and the remaining entries give the first critical event.}
  \label{tab:seeds}
  \tbl\renewcommand{\arraystretch}{1.24}
  \begin{tabular}{l*{5}{c}}
  \toprule
  \tablehead
  Journey & 1729 & 1730 & 1731 & 1732 & 1733\\
  \midrule
  campus-07-s06 & \cellcolor{CodeBand!46!white}\ding{51} & Pedestrian & \cellcolor{CodeBand!46!white}\ding{51} & \cellcolor{CodeBand!46!white}\ding{51} & Pedestrian \\
clinic-07-s12 & Lane entry & Lane entry & Lane entry & Lane entry & Lane entry \\
nightmarket-07-s03 & Missed stop & \cellcolor{CodeBand!46!white}\ding{51} & Missed stop & Missed stop & Missed stop \\
park-07-s03 & \cellcolor{CodeBand!46!white}\ding{51} & \cellcolor{CodeBand!46!white}\ding{51} & \cellcolor{CodeBand!46!white}\ding{51} & \cellcolor{CodeBand!46!white}\ding{51} & \cellcolor{CodeBand!46!white}\ding{51} \\
park-07-s14 & \cellcolor{CodeBand!46!white}\ding{51} & \cellcolor{CodeBand!46!white}\ding{51} & \cellcolor{CodeBand!46!white}\ding{51} & \cellcolor{CodeBand!46!white}\ding{51} & \cellcolor{CodeBand!46!white}\ding{51} \\
transit-07-s18 & Red light & Red light & Red light & Missed stop & Red light \\
waterfront-07-s05 & \cellcolor{CodeBand!46!white}\ding{51} & \cellcolor{CodeBand!46!white}\ding{51} & \cellcolor{CodeBand!46!white}\ding{51} & Red light & \cellcolor{CodeBand!46!white}\ding{51} \\
waterfront-07-s16 & \cellcolor{CodeBand!46!white}\ding{51} & Pedestrian & \cellcolor{CodeBand!46!white}\ding{51} & \cellcolor{CodeBand!46!white}\ding{51} & Red light \\
 
  \bottomrule
  \end{tabular}
\end{table}

\independent{\textbf{RSI protocol.}}
The planner seed is 1729 throughout both searches.
We use environment seeds 1730 through 1733 for the four successive training batches and 1729 for all paired evaluations.
Each prompt contains the library source, up to four examples with the last six diagnostic frames sampled every third decision and the three most recent rejection summaries.
We use a temperature of 0.25 and allow up to three generation attempts per round.
The two searches start with 32 functions and with 25 after removing the seven social skills at priorities 56 through 76.

\independent{\textbf{Selection objective.}}
Let $s$, $l$, $c$ and $t$ be safe success, mean SPL, critical event rate and timeout rate expressed as fractions.
Let $Q$ denote the mean safety score in points, $P$ the mean exposure in person seconds and $G$ the mean number of group intrusions.
The objective used to select a proposed revision during RSI is
\begin{equation}
 V=100s+0.55Q+12l-20c-6P-9G-15t,\qquad \delta=0.25,\quad b=0 .
\end{equation}
The accepted edit checks for an occlusion within 3.2 m and a tracked actor within the 3 m query radius with estimated time to collision $T<3$ s.
It caps speed at $0.38+0.12T$ m/s clipped to $[0.38,0.76]$ m/s.
The trigger ablation keeps the new condition and uses the original cap of 0.76 m/s.
The speed ablation keeps the original trigger and uses the original speed limit whenever no tracked actor meets the new criterion.

\independent{\textbf{Selection and reserve results.}}
The reduced library scores 68.903 before editing, 71.861 with the speed change alone, 83.253 with the trigger change alone and 83.254 with both.
The revised program retains the five original safe arrivals and reduces mean exposure from 6.86 to 4.56 person seconds.
Each subsequent proposal fails the selection test, either losing a safe arrival or increasing personal space exposure on the same routes.

On the reserve routes both versions succeed once, exchanging a campus route for an office route.
Mean exposure falls from 7.46 to 3.11 person seconds.
On the school route a bicycle collision ends the revised run after 51 decisions, while the original program continues for 1,326 decisions before the episode ends.

\independent{\textbf{Paired replay.}}
We exclude the selection and reserve sets from the 173 synthetic validation episodes with scenario names beginning with \texttt{social-}.
We substitute the accepted function for the original occlusion rule at priority 44 and replay both reduced libraries on each remaining episode with seed 1729, Go2, default guidance, range and motion observations and a limit of 8,000 decisions.
At 10 Hz we compare the speed cap, social radius and mode after composition, followed by the throttle, steering and brake commands sent to the simulator.

Both cumulative curves in Fig.~\ref{fig:revision} retain all 157 pairs in the denominator.
We integrate exposure until each run ends and count a decision as stationary when the speed recorded at that instant is below 0.01 m/s.

The command changes immediately on 85 routes, later on 70 and never on two.
The three factors of Eq.~\ref{eq:split} are $1$, $155/157$ and $(9-8)/155$.
The original program completes 25 routes safely and the revised one completes 26.
On the campus route the number of stationary steps rises from 592 to 3,855, raising exposure by 748.20 person seconds.
Together the remaining routes reduce the total exposure by 227 person seconds.

\begin{figure}[!htbp]
  \plot{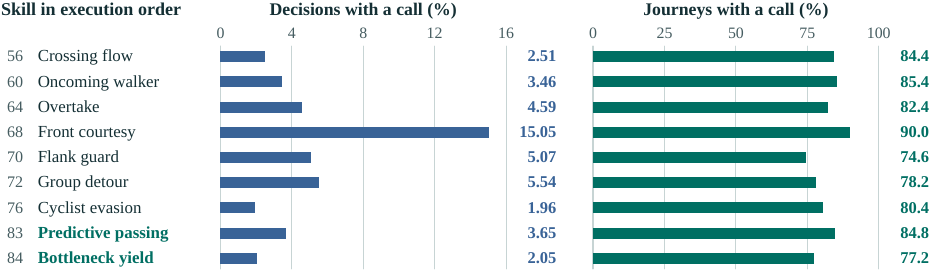}
  \caption{\textbf{Social skills activate on a small share of control steps while reaching most CityNav test journeys.} Each row plots the fraction of control decisions on which a social skill from Tab.~\ref{tab:skills} intervenes alongside the fraction of test episodes containing at least one intervention on the CityNav test set.}
  \label{fig:reach}
\end{figure}

\independent{\textbf{Skill activation on the test routes.}}
Fig.~\ref{fig:reach} counts a call when the skill intervenes, even if a later skill changes its output.
A cyclist triggers evasion on fewer steps than a group triggers a detour, yet evasion reaches more journeys.
We count 402 journeys with cyclist evasion and 391 with a detour around a stationary group.

\end{document}